\documentclass[lettersize,journal]{IEEEtran}
\usepackage{amsmath,amsfonts}
\usepackage{algorithmic}
\usepackage{algorithm}
\usepackage{array}
\usepackage[caption=false,font=normalsize,labelfont=sf,textfont=sf]{subfig}
\usepackage{textcomp}
\usepackage{stfloats}
\usepackage{url}
\usepackage{verbatim}
\usepackage{graphicx}
\usepackage{cite}
\usepackage{amssymb}
\usepackage{xcolor}
\usepackage{colortbl,booktabs,pifont,multirow,gensymb}
\usepackage{makecell}
\usepackage{tikz}
\usepackage{xspace}
\usepackage{hyperref}
\usepackage{cleveref}
\definecolor{eccvblue}{rgb}{0.12,0.49,0.85}
\hypersetup{breaklinks,colorlinks,citecolor=eccvblue,linkcolor=eccvblue,urlcolor=eccvblue}
\crefname{section}{Sec.}{Secs.}
\Crefname{section}{Section}{Sections}
\crefname{table}{Table}{Tables}
\Crefname{table}{Table}{Tables}
\crefname{figure}{Fig.}{Figs.}
\Crefname{figure}{Figure}{Figures}

\makeatletter
\DeclareRobustCommand\onedot{\futurelet\@let@token\@onedot}
\def\@onedot{\ifx\@let@token.\else.\null\fi\xspace}

\def\vs{\emph{vs}\onedot}

\makeatother
\begin{document}

\title{Frequency-Aware Spatial Alignment for Oriented Object Detection in Remote Sensing Images}

\author{Changyu Gu,~\IEEEmembership{Graduate Student Member,~IEEE}, Ying Fu,~\IEEEmembership{Senior Member,~IEEE,} Linwei Chen, and Lin Gu
\thanks{This work was supported by the National Natural Science Foundation of China (62671049, 62331006). \textit{(Corresponding author: Ying Fu.)}}
\thanks{Changyu Gu is with the School of Computer Science and Technology, Beijing Institute of Technology, Beijing, China (e-mail: guchangyu@bit.edu.cn).}
\thanks{Ying Fu is with the School of Computer Science and Technology and the State Key Laboratory of CNS/ATM, Beijing Institute of Technology, Beijing, China (e-mail: fuying@bit.edu.cn).}
\thanks{Linwei Chen is with The University of Hong Kong, Hong Kong SAR, China. (e-mail: chenlinwei.ai@gmail.com).}
\thanks{Lin Gu is with the Research Institute of Electrical Communication, Tohoku University, Sendai, Japan (e-mail: lin@tohoku.ac.jp).}%
\thanks{This is the authors' accepted manuscript of an article published in \textit{IEEE Transactions on Geoscience and Remote Sensing}. The published version is available at \protect\href{https://doi.org/10.1109/TGRS.2026.3763780}{https://doi.org/10.1109/TGRS.2026.3763780}.}%
\thanks{\textcopyright{} 2026 IEEE. Personal use of this material is permitted. Permission from IEEE must be obtained for all other uses, in any current or future media, including reprinting/republishing this material for advertising or promotional purposes, creating new collective works, for resale or redistribution to servers or lists, or reuse of any copyrighted component of this work in other works.}}
\markboth{IEEE Transactions on Geoscience and Remote Sensing}%
{Gu \MakeLowercase{\textit{et al.}}: Frequency-Aware Spatial Alignment}

\maketitle

\begin{abstract}
Feature Pyramid Networks (FPNs) are widely used for multi-scale oriented object detection in remote sensing images. In the top-down pathway of FPN, deep semantic features are upsampled and fused with shallow features. This design propagates semantic information, but fine object-boundary cues in deep features can be weakened after repeated downsampling. Shallow features retain rich high-frequency boundary details, yet simply injecting them into the pyramid is not reliable in complex aerial scenes. The main difficulty lies in two aspects: object-boundary details from shallow features can be spatially misaligned with deep semantic responses, and background edges or textures can produce strong high-frequency responses that interfere with object localization. To address these problems, we propose Frequency-Aware Spatial Alignment (FASA), which serves as a plug-in enhancement for FPN. FASA first extracts shallow high-frequency details and uses Deformable Wavelet Alignment to align them under deep semantic guidance. It then applies Semantic Gating to suppress background high-frequency responses without object-level support. Finally, Wavelet-Guided Feature Reconstruction generates enhanced pyramid features from the aligned and filtered high-frequency components. Experiments on DOTA-v1.0, DOTA-v1.5, DIOR-R, and HRSC2016 show that our FASA can consistently improve representative detectors under different settings, validating the efficacy of our approach. The code is made publicly available at \href{https://github.com/gcy0423/FASA}{https://github.com/gcy0423/FASA}.
\end{abstract}


\IEEEpeerreviewmaketitle

\section{Introduction}
\label{sec:intro}

\IEEEPARstart{F}{eature} Pyramid Networks (FPNs)~\cite{fpn} are widely used in remote sensing oriented object detection because they fuse multi-scale features for small, dense, and arbitrarily oriented objects. In this task, fine object boundaries are closely related to angle regression and rotated box overlap~\cite{dcl,gwd,kld,probiou}. However, the top-down pathway of FPN~\cite{fpn} mainly upsamples deep semantic features with fixed interpolation. Repeated downsampling can weaken high-frequency boundary details in deep features~\cite{aliasing1,aliasing2,wavecnet}. Although shallow features still contain rich boundary details, simply fusing them with deep features is not sufficient for accurate oriented detection in complex remote sensing scenes, leaving two challenges unresolved.

\begin{figure}[t]
	\centering
	\includegraphics[width=\linewidth]{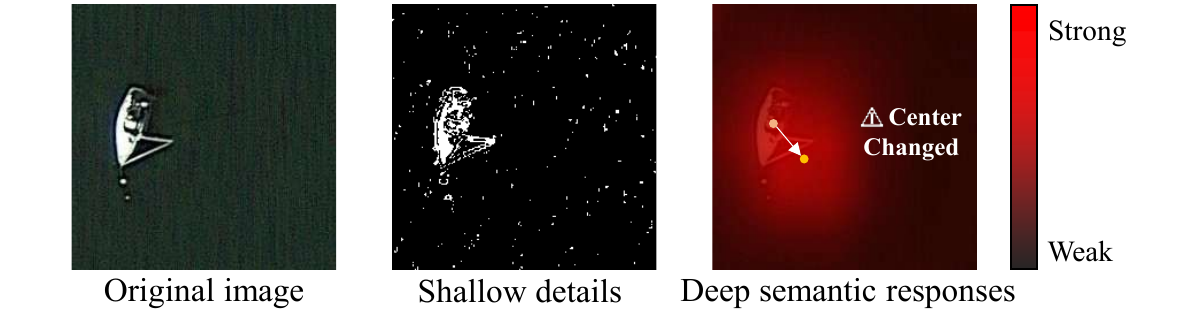}
	\caption{\textbf{Cross-level misalignment of object-boundary details in FPN-based remote sensing detection.}
		Shallow features preserve fine object boundaries, while the deep feature gives a more semantic but spatially shifted response. Simply fusing shallow high-frequency details with deep semantic features will mismatch object boundaries and semantic responses.}
	\label{fig:teaser_misalign}
\end{figure}

The first challenge is \textbf{cross-level spatial misalignment of object-boundary details}. Shallow features contain fine object boundaries, while deep features contain strong object semantics. However, their response centers can be different due to repeated downsampling and top-down upsampling~\cite{aliasing1,aliasing2,wavecnet}. As illustrated in \cref{fig:teaser_misalign}, simply fusing them can cause cross-level misalignment between object boundaries and semantic responses, which is particularly important for oriented object detection. Small boundary offsets can affect angle regression and reduce rotated IoU for densely arranged objects.

\begin{figure}[t]
	\centering
	\begin{minipage}{0.05\linewidth}
		\centering
		\rotatebox{90}{\scriptsize Original images}
	\end{minipage}\hfill%
	\begin{minipage}{0.94\linewidth}
		\includegraphics[width=0.22\linewidth]{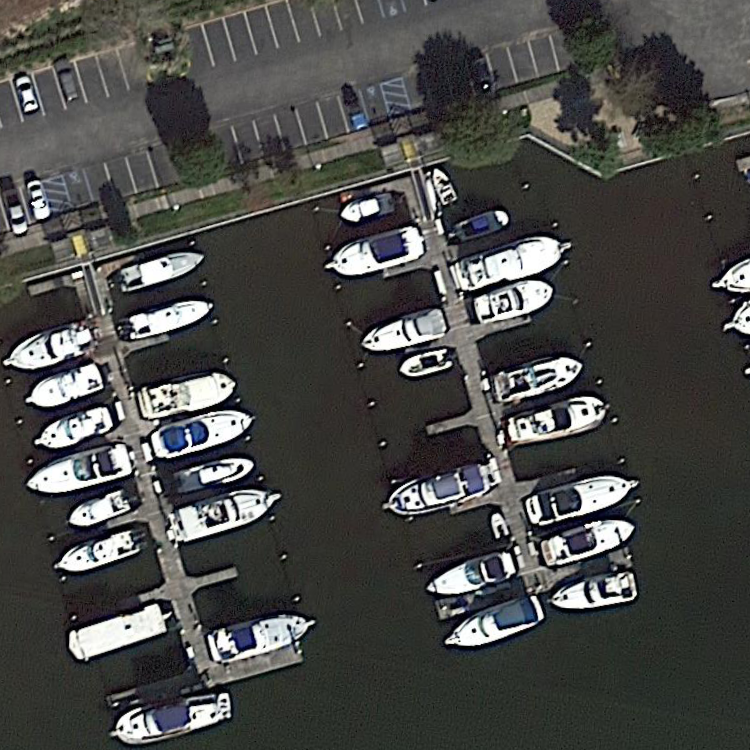}\hfill%
		\includegraphics[width=0.22\linewidth]{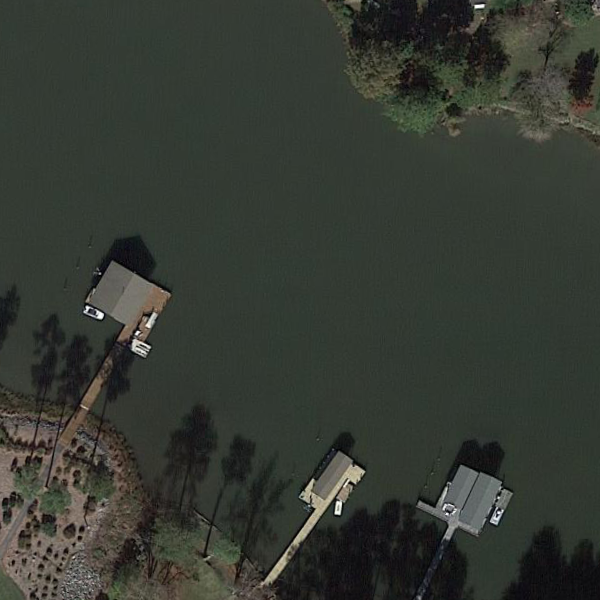}\hfill%
		\includegraphics[width=0.22\linewidth]{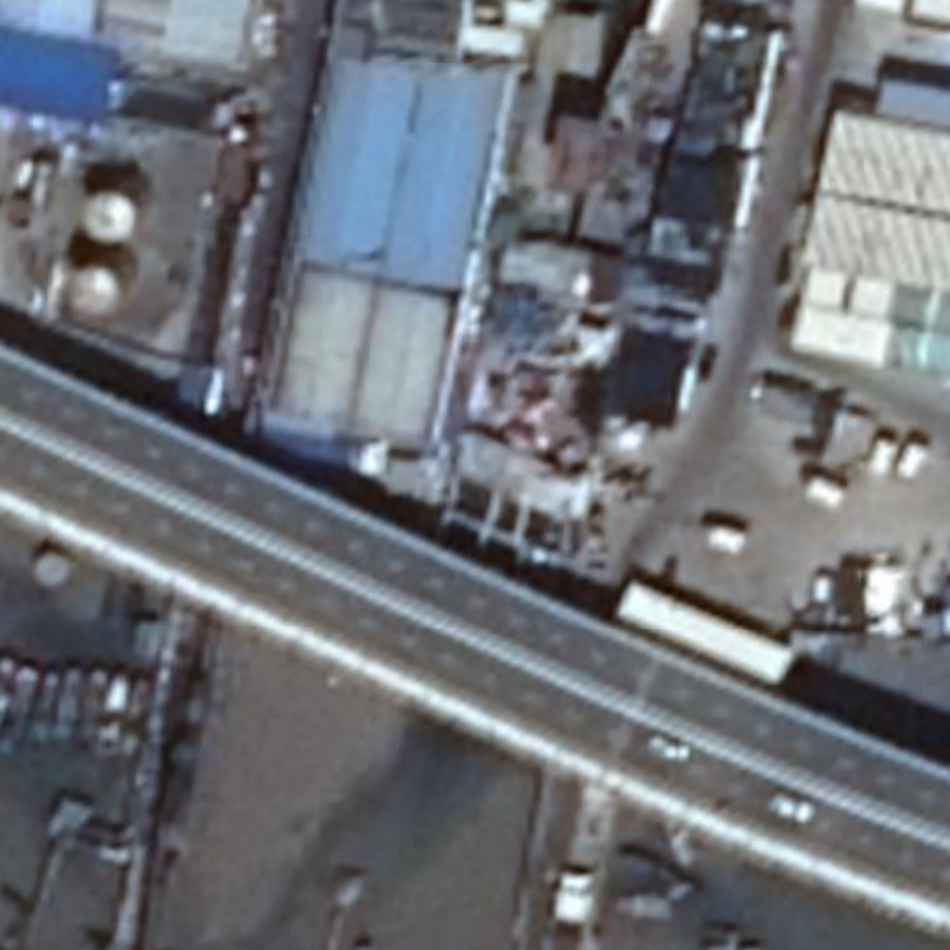}\hfill%
		\includegraphics[width=0.22\linewidth]{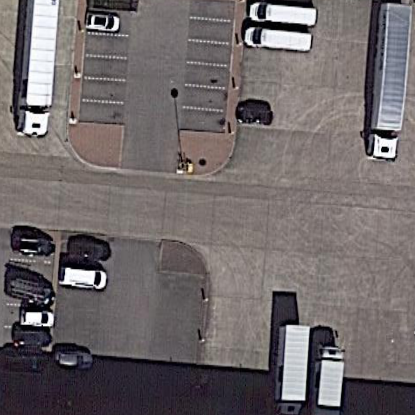}\hfill%
		\includegraphics[width=0.11\linewidth]{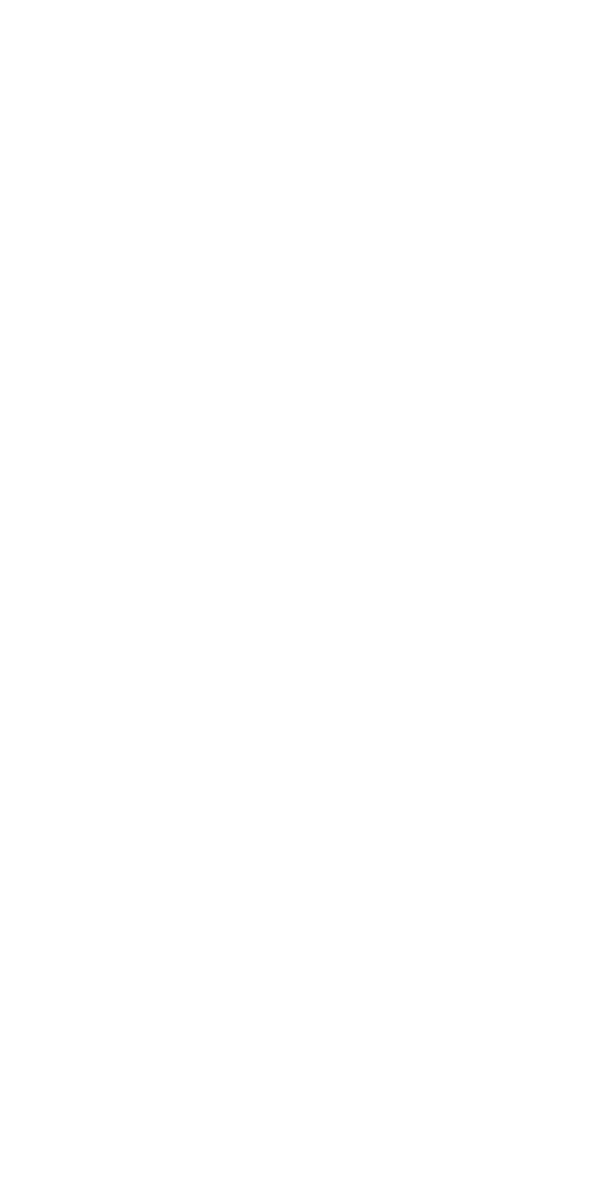}
	\end{minipage}
	\begin{minipage}{0.05\linewidth}
		\centering
		\rotatebox{90}{\scriptsize Response map}
	\end{minipage}\hfill%
	\begin{minipage}{0.94\linewidth}
		\includegraphics[width=0.22\linewidth]{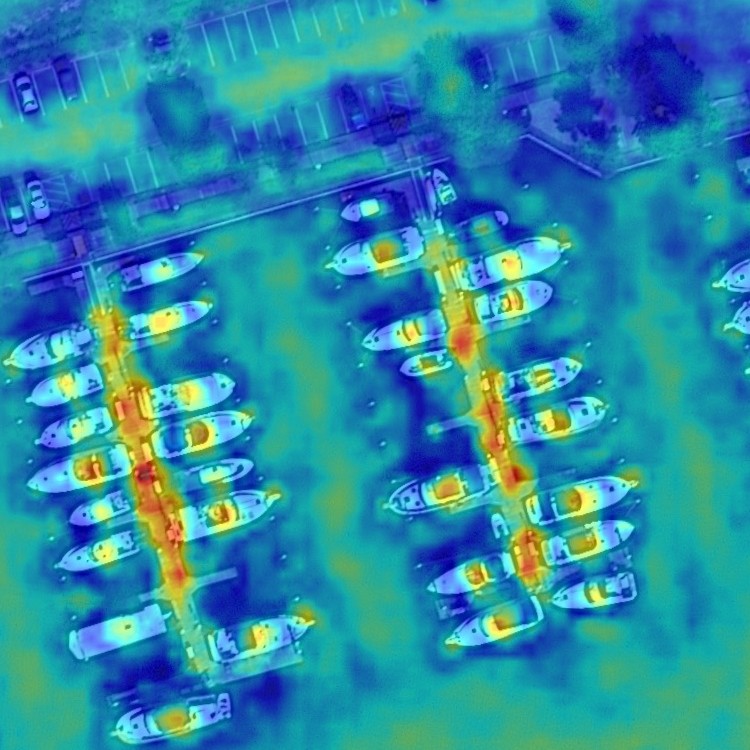}\hfill%
		\includegraphics[width=0.22\linewidth]{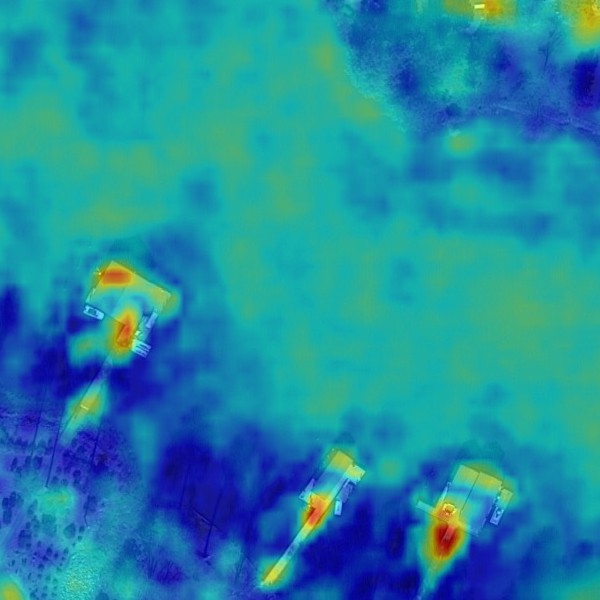}\hfill%
		\includegraphics[width=0.22\linewidth]{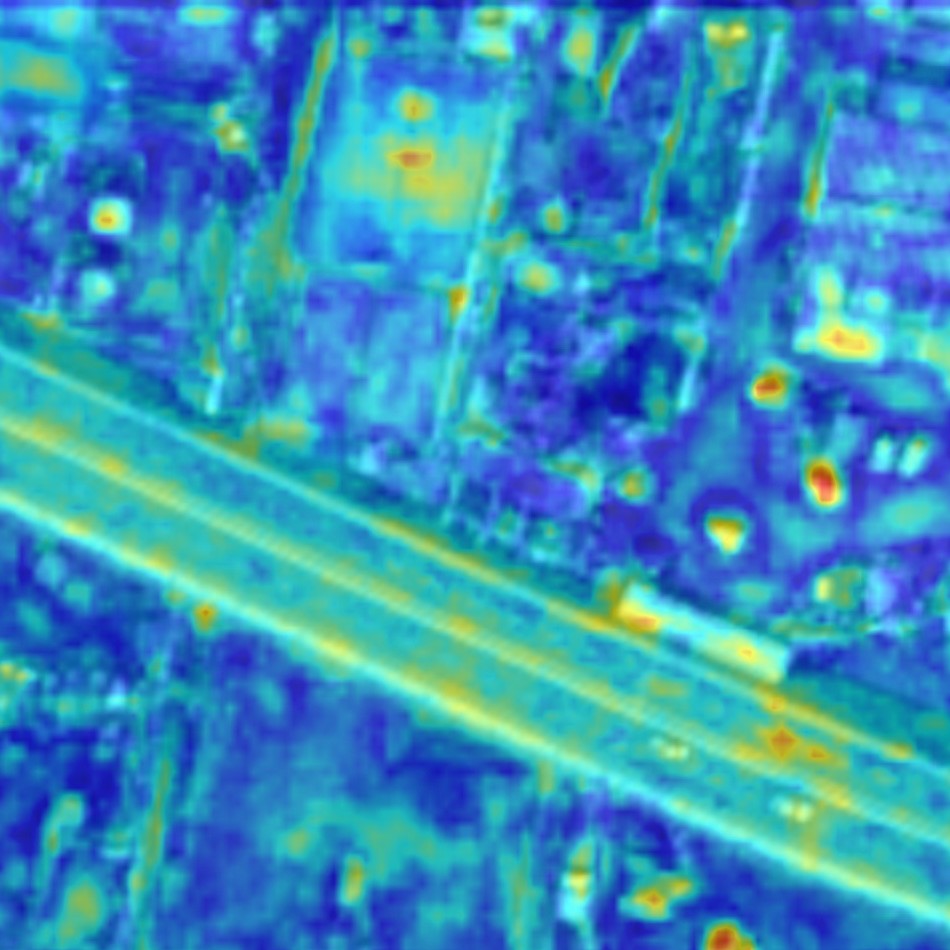}\hfill%
		\includegraphics[width=0.22\linewidth]{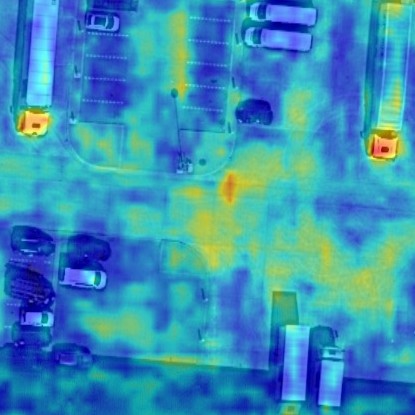}\hfill%
		\includegraphics[width=0.11\linewidth]{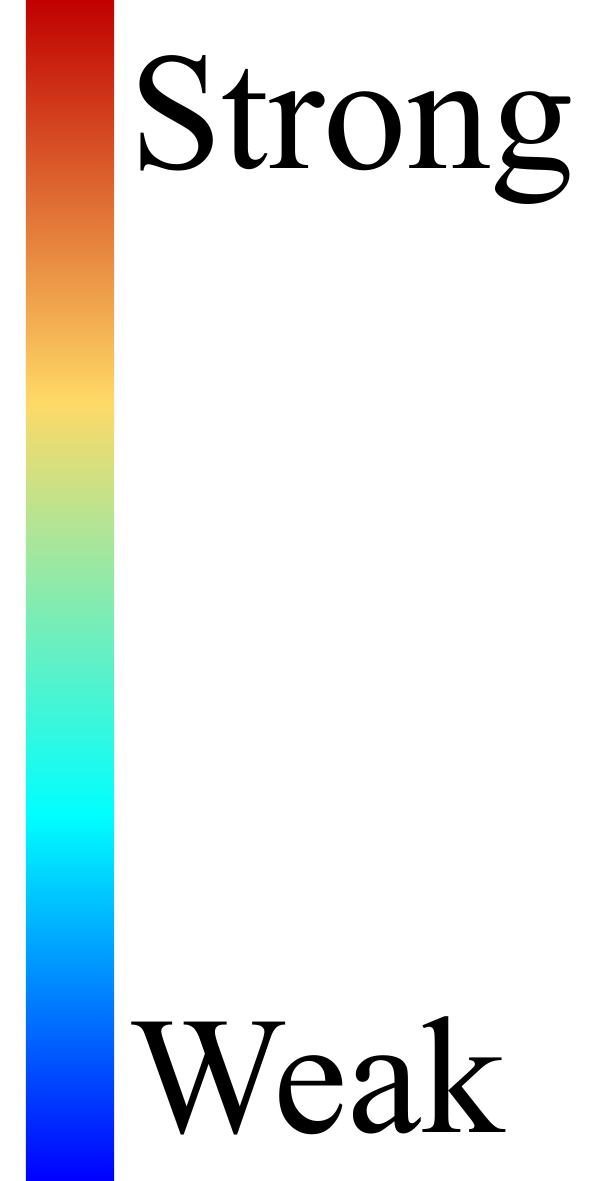}
	\end{minipage}
	\caption{\textbf{Background interference in remote sensing images.}
		The spatial response maps show strong responses from both object boundaries and structured backgrounds, such as roads, water surfaces, roofs, and dense man-made facilities. These background responses can interfere with object localization, especially for small or densely arranged objects.}
	\label{fig:teaser_interference}
\end{figure}

The second challenge is \textbf{high-frequency background interference}. Remote sensing images often contain complex aerial backgrounds, such as ocean waves, forest canopies, building textures, road markings, and dense man-made structures~\cite{zongshu1,zongshu2}. Most of these background patterns produce strong high-frequency responses, which can interfere with oriented object detection, especially for small or densely arranged objects. Therefore, simply fusing shallow high-frequency details will bring more background interference and weaken object-related boundary cues that are helpful for object localization.

Existing FPN~\cite{fpn} enhancements improve feature fusion from different aspects, including bottom-up aggregation~\cite{panet}, dynamic upsampling~\cite{carafe,dysample}, spatial alignment~\cite{fapn,sapa}, and frequency-aware fusion~\cite{chen2024freqfusion}. These methods differ in their treatment of spatial alignment and frequency information. Spatial alignment methods focus on geometric shifts but do not explicitly filter background high-frequency responses. Frequency-aware fusion methods such as FreqFusion combine frequency filtering with the resampling of deep features. Therefore, in remote sensing oriented detection, shallow high-frequency details should be aligned with deep semantics and filtered to suppress background interference before fusion.

To address these issues, we propose \textbf{Frequency-Aware Spatial Alignment (FASA)}, a plug-in strategy for enhancing FPN-based remote sensing oriented object detection. FASA follows an align-filter-reconstruct design and consists of three modular components: Deformable Wavelet Alignment (DWA), Semantic Gating, and Wavelet-Guided Feature Reconstruction (WGFR). FASA first extracts shallow high-frequency details, and DWA aligns them with deep semantic features, reducing the misalignment between object boundaries and semantic responses. Semantic Gating then uses deep semantic information to suppress background high-frequency interference and keep object-related boundary cues. Finally, WGFR adaptively combines the aligned and filtered boundary details with the top-down semantic feature to generate the enhanced pyramid feature.

Since FASA follows the standard multi-scale feature interfaces of FPN, it can be integrated into various FPN-based detectors without redesigning the backbone or detection head. We conduct comprehensive experiments on widely used remote sensing benchmarks, including DOTA-v1.0~\cite{dota}, DOTA-v1.5~\cite{dota}, DIOR-R~\cite{dior}, and HRSC2016~\cite{hrsc2016}. We compare FASA with representative feature-fusion and upsampling alternatives under the same settings, and further evaluate its generalization across different backbones, detector architectures, and supervision paradigms. These results show that FASA consistently improves detection performance across all evaluated configurations.

Our main contributions can be summarized as follows:
\begin{itemize}
	\item We identify and analyze two coupled challenges in FPN-based oriented object detection in remote sensing: cross-level spatial misalignment of object-boundary details and background high-frequency interference.
	\item We propose FASA, an align-filter-reconstruct enhancement that aligns shallow high-frequency details with deep semantics, suppresses background interference, and reconstructs enhanced pyramid features.
	\item We conduct systematic experiments across multiple datasets, backbones, detectors, and supervision settings, showing the effectiveness of the proposed strategy.
\end{itemize}

\section{Related Work}
\label{sec:related}

In this section, we review existing literature on oriented object detection, analyze feature alignment and dynamic upsampling techniques, and discuss the application of wavelet-based deep learning in vision tasks.
	
\subsection{Oriented Object Detection}
Oriented object detection in remote sensing faces challenges of arbitrary orientations and dense distributions. Driven by the broad success of deep learning across various computer vision applications~\cite{kai1,kai2,cje0,cje1,cje2,zhu1,zhu2,rui1,song1}, remote sensing detection has also rapidly evolved. Early methods used direct angle regression, while recent approaches introduced classification-based methods like CSL~\cite{csl} and DCL~\cite{dcl}, or Gaussian distributions like GWD~\cite{gwd}, KLD~\cite{kld} and ProbIoU~\cite{probiou} to solve boundary discontinuity. For feature extraction, specialized backbones such as LSKNet~\cite{lsknet}, PKINet~\cite{pkinet}, and GRA~\cite{gra} have been proposed to capture large dynamic contexts and extract multi-scale rotation-aware features. In feature pyramid design, FPN~\cite{fpn} has been widely used to fuse multi-scale features. Its top-down pathway usually relies on fixed nearest-neighbor or bilinear interpolation to resize low-resolution semantic features. These operators are simple and efficient, but they fail to explicitly preserve fine boundary cues that are weakened in deep feature maps. Therefore, explicit high-frequency compensation remains important for the precise localization of dense and oriented objects.
	
\subsection{Feature Alignment and Dynamic Upsampling}
To address the spatial misalignment during FPN~\cite{fpn} upsampling, previous works have explored various feature alignment strategies. FaPN~\cite{fapn} utilizes deformable convolutions to explicitly predict spatial offsets for pixel-level geometric alignment. SAPA~\cite{sapa} introduces a spatial-aware pixel alignment module by computing feature similarities to guide the resampling process, while DySample~\cite{dysample} learns dynamic sampling points to achieve efficient upsampling without the heavy computational cost of dynamic kernels. These spatial-wise methods primarily focus on spatial adaptation without explicitly decoupling frequency components, which is insufficient for remote sensing imagery with complex backgrounds. Additionally, methods like FADA~\cite{fada} perform statistical alignment of feature distributions for domain adaptation. Since they target domain gaps rather than pixel-level geometric misalignments, they are orthogonal to our focus.
	
Another direction to improve the top-down pathway is dynamic upsampling and fusion. A representative method is CARAFE~\cite{carafe}, which predicts content-aware reassembly kernels based on local features to replace fixed interpolation rules. Alternatively, FreqFusion~\cite{chen2024freqfusion} combines adaptive frequency filtering with offset-guided resampling of high-level features. Conversely, lacking explicit frequency constraints, dynamic spatial upsamplers~\cite{carafe} tend to over-sharpen and amplify task-irrelevant high-frequency background responses in aerial scenes, which interferes with the localization of small dense objects.

\subsection{Wavelet-based Deep Learning}
Discrete Wavelet Transform (DWT) explicitly decouples feature maps into low-frequency semantics and high-frequency details. In image classification, architectures like Spectral Pooling~\cite{spectralpool}, Wavelet Pooling~\cite{waveletpool}, and WaveCNet~\cite{wavecnet} integrate DWT to replace standard pooling layers, deliberately discarding high-frequency subbands to enhance noise robustness and translation invariance. Conversely, image restoration models such as MWCNN~\cite{mwcnn} rely on Inverse DWT (IDWT) to losslessly reconstruct high-resolution textures without introducing checkerboard artifacts. Recently, wavelet integration has also emerged in remote sensing object detection to preserve sub-pixel features of tiny objects or to filter specific extreme high-frequency bands like the HH subband~\cite{hhselect}. However, directly applying IDWT for FPN~\cite{fpn} upsampling in deep detectors remains problematic because shallow high-frequency details can be spatially misaligned with deep semantic features and can contain strong background responses. Therefore, unlike classification paradigms that discard high frequencies, or restoration paradigms that assume strict spatial alignment, our method explicitly calibrates the spatial shifts of high-frequency components, suppresses background high-frequency interference, and utilizes learnable frequency reconstruction as a complementary residual branch.

\section{Method}
\label{sec:methods}

In this section, we present the proposed Frequency-Aware Spatial Alignment (FASA) strategy. FASA is built on the standard FPN feature-fusion pathway. It keeps the same input-output interface as FPN and does not change the detection head. The key idea is to add a frequency-aware branch into the top-down fusion path. This branch extracts shallow high-frequency details, aligns their spatial positions, filters background high-frequency responses, and reconstructs the enhanced pyramid feature in a learnable way.

\subsection{Overview}

Let $\mathbf{B}^l \in \mathbb{R}^{c_l \times 2H \times 2W}$ and $\mathbf{C}^l \in \mathbb{R}^{d \times 2H \times 2W}$ denote the backbone output and its lateral projection at level $l$, respectively. Let $\mathbf{P}^{l+1} \in \mathbb{R}^{d \times H \times W}$ denote the deeper top-down feature from the next pyramid level. Standard FPN upsamples $\mathbf{P}^{l+1}$ by interpolation and fuses it with $\mathbf{C}^l$:
\begin{equation}
	\mathbf{P}_{\mathrm{fpn}}^l =
	\psi_l\left(\mathbf{C}^l + \operatorname{Up}(\mathbf{P}^{l+1})\right),
\end{equation}
where $\operatorname{Up}(\cdot)$ denotes nearest-neighbor or bilinear upsampling, and $\psi_l(\cdot)$ is the output convolution at level $l$. This design is simple and effective. However, since $\mathbf{P}^{l+1}$ is a low-resolution deep feature, the interpolated feature mainly propagates semantic information and does not explicitly preserve high-frequency boundary cues useful for oriented object localization.

FASA retains the standard FPN path for semantic propagation and adds a detail branch in which alignment and semantic gating are performed. The standard upsampled feature is denoted as
\begin{equation}
	\hat{\mathbf{P}}^{l} = \operatorname{Up}(\mathbf{P}^{l+1}),
\end{equation}
where $\hat{\mathbf{P}}^{l} \in \mathbb{R}^{d \times 2H \times 2W}$. In parallel, FASA generates a reconstructed feature $\mathbf{P}_{\mathrm{rec}}^l \in \mathbb{R}^{d \times 2H \times 2W}$ from $\mathbf{B}^l$ and $\mathbf{P}^{l+1}$. The fused feature is computed as
\begin{equation}
	\mathbf{P}^l =
	\mathbf{C}^l + \hat{\mathbf{P}}^{l} + \boldsymbol{\gamma}_l \odot \mathbf{P}_{\mathrm{rec}}^l,
\end{equation}
where $\boldsymbol{\gamma}_l$ is a learnable channel-wise scale and $\odot$ denotes channel-wise multiplication. It is initialized to a small value, so the model starts close to the standard FPN at the early training stage.

\begin{figure*}[t]
	\centering
	\includegraphics[width=\linewidth]{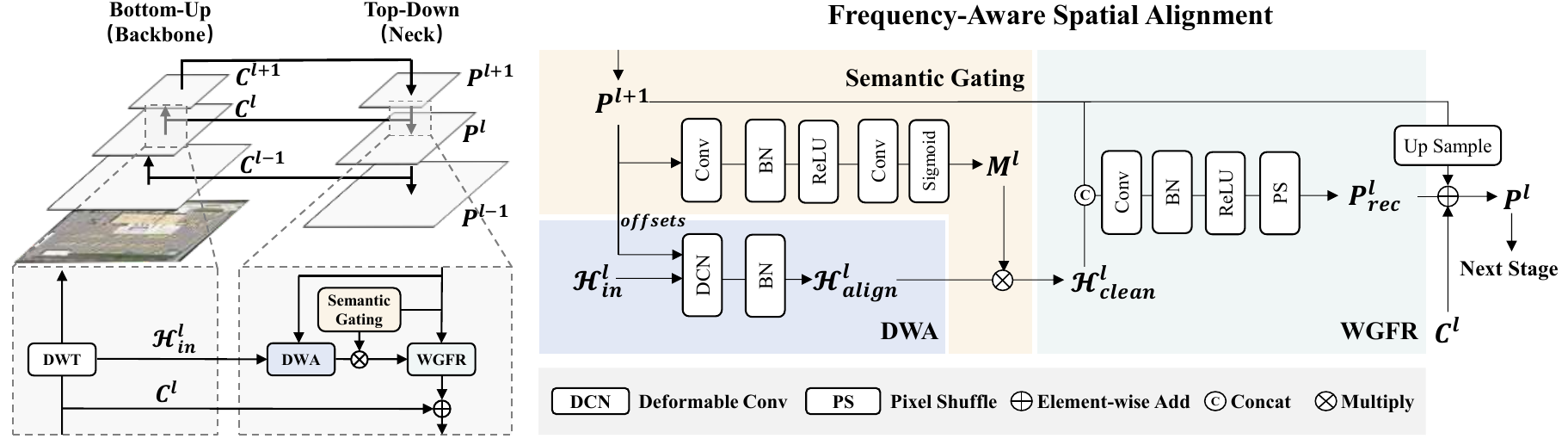}
	\caption{\textbf{Details of FASA.} Haar details from shallow backbone outputs are projected and aligned using deep semantic guidance. Semantic Gating weights the aligned details before WGFR combines them with the deep feature to produce the residual feature contribution.}
	\label{fig:method}
\end{figure*}

As shown in \cref{fig:method}, the detail branch contains four steps. First, a Haar DWT is applied to $\mathbf{B}^l$, and the retained LH, HL, and HH subbands pass through a separate channel projection:
\begin{equation}
    \boldsymbol{\mathcal{H}}_{\mathrm{in}}^l =
    \phi_l\left(\mathcal{D}_{\mathrm{HF}}(\mathbf{B}^l)\right),
\end{equation}
where $\phi_l$ is a $1 \times 1$ convolution followed by batch normalization (BN), mapping $3c_l$ channels to $3d$ channels, and $\boldsymbol{\mathcal{H}}_{\mathrm{in}}^l \in \mathbb{R}^{3d \times H \times W}$. The LL subband is not used, and $\mathbf{P}^{l+1}$ provides the deep semantic reference. Second, DWA aligns the projected details using deep semantic guidance. Third, Semantic Gating weights the aligned details. Finally, WGFR combines the processed details with the deep feature. Aligning the details first allows the semantic gate to weight spatially corresponding responses before reconstruction. This process is written as
\begin{equation}
    \begin{aligned}
        \boldsymbol{\mathcal{H}}_{\mathrm{in}}^l
        &= \phi_l\left(\mathcal{D}_{\mathrm{HF}}(\mathbf{B}^l)\right),\\
        \boldsymbol{\mathcal{H}}_{\mathrm{align}}^l
        &= \mathcal{A}_{\mathrm{DWA}}(\boldsymbol{\mathcal{H}}_{\mathrm{in}}^l, \mathbf{P}^{l+1}),\\
        \boldsymbol{\mathcal{H}}_{\mathrm{clean}}^l
        &= \mathcal{G}(\boldsymbol{\mathcal{H}}_{\mathrm{align}}^l, \mathbf{P}^{l+1}),\\
        \mathbf{P}_{\mathrm{rec}}^l
        &= \mathcal{R}(\mathbf{P}^{l+1}, \boldsymbol{\mathcal{H}}_{\mathrm{clean}}^l),
    \end{aligned}
\end{equation}
where $\mathcal{D}_{\mathrm{HF}}$ extracts the Haar detail subbands, $\mathcal{A}_{\mathrm{DWA}}$ denotes deep-guided alignment, $\mathcal{G}$ denotes semantic gating, and $\mathcal{R}$ denotes WGFR. Since the final FPN output $\mathbf{P}_{\mathrm{out}}^l=\psi_l(\mathbf{P}^l)$ has the same shape as the standard FPN output, FASA can be used as a plug-in feature-fusion module for different FPN-based detectors.

\subsection{Deformable Wavelet Alignment}

The shallow high-frequency details $\boldsymbol{\mathcal{H}}_{\mathrm{in}}^l$ are obtained by projecting the Haar detail subbands extracted from $\mathbf{B}^l$. The semantic reference $\mathbf{P}^{l+1}$ comes from a deeper pyramid level. Due to downsampling and feature transformation, their spatial responses can follow different reference frames. Directly fusing them can create ghosting artifacts and weaken box localization. DWA uses object-level context from deep semantic features to predict sampling offsets for aligning shallow high-frequency details.

DWA predicts sampling offsets and modulation weights from the deep semantic feature and uses them to align the projected high-frequency subbands through modulated deformable convolution (DCN). The prediction is written as
\begin{equation}
    (\Delta \mathbf{O}^l,\mathbf{S}^l) =
    \mathcal{F}_{\mathrm{off}}(\mathbf{P}^{l+1}),
\end{equation}
where $\Delta \mathbf{O}^l \in \mathbb{R}^{2K^2 \times H \times W}$, $\mathbf{S}^l \in [0,1]^{K^2 \times H \times W}$, and $K=3$ by default. The predictor applies a Sigmoid to the modulation logits. The projected details are then sampled as
\begin{equation}
    \boldsymbol{\mathcal{H}}_{\mathrm{align}}^l =
    \operatorname{BN}\left(
    \operatorname{DCN}(\boldsymbol{\mathcal{H}}_{\mathrm{in}}^l,\Delta \mathbf{O}^l,\mathbf{S}^l)
    \right).
\end{equation}
BN normalizes the aligned features before semantic gating.

\subsection{Semantic Gating}

After DWA, the shallow high-frequency details are spatially calibrated. However, they still contain responses from complex backgrounds. In remote sensing images, waves, trees, roofs, roads, and repeated textures can all generate strong high-frequency activations, which are not always useful for detection. Semantic Gating is used to suppress background high-frequency responses that do not have object-level support.

The gating mask is generated from the deep semantic feature $\mathbf{P}^{l+1}$, not from the high-frequency branch itself. This design follows a simple assumption: object-related boundaries should be supported by deep semantic responses, while many background textures have weak object-level support. We use a spatial mask instead of a full channel-spatial attention map. This keeps the module simple and applies the same spatial selection to the three high-frequency subbands after channel projection and alignment.

Given $\mathbf{P}^{l+1}$, we first use a $1 \times 1$ convolution to reduce the channel dimension:
\begin{equation}
	\mathbf{Z}^l =
	\delta\left(
	\operatorname{BN}\left(\mathbf{W}_{g1} * \mathbf{P}^{l+1}\right)
	\right),
\end{equation}
where $\mathbf{W}_{g1} \in \mathbb{R}^{\frac{d}{r} \times d \times 1 \times 1}$, $r$ is the reduction ratio, $\delta(\cdot)$ denotes ReLU, and $*$ denotes convolution. Then another $1 \times 1$ convolution and a Sigmoid function are used to generate the spatial mask:
\begin{equation}
	\mathbf{M}^l =
	\sigma(\mathbf{W}_{g2} * \mathbf{Z}^l),
\end{equation}
where $\mathbf{W}_{g2} \in \mathbb{R}^{1 \times \frac{d}{r} \times 1 \times 1}$, $\sigma(\cdot)$ denotes the Sigmoid function, and $\mathbf{M}^l \in \mathbb{R}^{1 \times H \times W}$.

The mask is broadcast along the channel dimension and multiplied with the aligned high-frequency feature:
\begin{equation}
	\boldsymbol{\mathcal{H}}_{\mathrm{clean}}^l(c,i,j)
	=
	\boldsymbol{\mathcal{H}}_{\mathrm{align}}^l(c,i,j)
	\mathbf{M}^l(1,i,j),
	\quad c=1,\ldots,3d.
\end{equation}
This operation is a soft filter. It does not remove all high-frequency details. Instead, it reduces background responses at locations with weak object-level support and keeps object-related boundary cues for the reconstruction stage.

\subsection{Wavelet-Guided Feature Reconstruction}

After alignment and gating, WGFR reconstructs a high-resolution feature from the deep semantic feature and the processed high-frequency details. It combines these inputs through learnable channel mixing followed by spatial rearrangement.

We first concatenate the semantic feature $\mathbf{P}^{l+1}$ and the processed detail feature $\boldsymbol{\mathcal{H}}_{\mathrm{clean}}^l$:
\begin{equation}
	\mathbf{U}^l =
	\operatorname{Concat}(\mathbf{P}^{l+1}, \boldsymbol{\mathcal{H}}_{\mathrm{clean}}^l),
\end{equation}
where $\mathbf{U}^l \in \mathbb{R}^{4d \times H \times W}$. The first $d$ channels contain the deep semantic feature, and the remaining $3d$ channels contain the processed wavelet-derived details.

Feature mixing is implemented by a $1 \times 1$ convolution followed by BN and ReLU:
\begin{equation}
    \mathbf{V}^l =
    \operatorname{ReLU}\left(\operatorname{BN}\left(\mathbf{W}_{\mathrm{mix}} * \mathbf{U}^l\right)\right),
\end{equation}
where $\mathbf{W}_{\mathrm{mix}} \in \mathbb{R}^{4d \times 4d \times 1 \times 1}$ and $\mathbf{V}^l \in \mathbb{R}^{4d \times H \times W}$. This operation mixes the semantic and processed detail channels before spatial rearrangement.

We then apply PixelShuffle with an upscale factor of 2:
\begin{equation}
	\mathbf{P}_{\mathrm{rec}}^l =
	\operatorname{PS}(\mathbf{V}^l),
	\quad
	\operatorname{PS}:
	\mathbb{R}^{4d \times H \times W}
	\rightarrow
	\mathbb{R}^{d \times 2H \times 2W}.
\end{equation}
PixelShuffle rearranges the learned channel responses into a high-resolution feature map.

Directly adding high-frequency reconstruction can disturb the pretrained feature distribution at the start of training. Therefore, as defined in the overview, we use the learnable channel-wise scale $\boldsymbol{\gamma}_l$ to control the strength of the reconstructed branch. The scale $\boldsymbol{\gamma}_l$ is initialized to $1 \times 10^{-4}$, so FASA behaves close to the standard FPN at the beginning of training. During training, the scale adapts the contribution of the detail branch.

\section{Experiments}
\label{sec:experiments}

In this section, we describe the experimental settings, including the benchmark datasets, evaluation metrics, evaluated detectors, and implementation protocols. We then report quantitative comparisons on four remote sensing benchmarks under fully supervised and point-supervised settings. Finally, we compare FASA with representative feature-fusion and upsampling alternatives to evaluate whether the proposed design provides consistent gains beyond generic FPN enhancement. Further ablation studies, generalization analyses, efficiency analyses, and feature visualizations are presented in the Discussion section.
	
\begin{table*}[t]
	\centering
	\caption{Comparisons with state-of-the-art methods on DOTA-v1.0~\cite{dota} dataset with single scale training and testing. The best and second-best mAP results are highlighted in \textbf{bold} and \underline{underline}, respectively.}
	\label{tab:dota}
	\setlength{\tabcolsep}{1.8mm}
	\resizebox{\linewidth}{!}{%
		\begin{tabular}{l|ccccccccccccccc|c}
			\toprule
			Method & PL & BD & BR & GTF & SV & LV & SH & TC & BC & ST & SBF & RA & HA & SP & HC & mAP \\ 
			\midrule
			R. F-RCNN~{\color{gray}{\tiny [PAMI17]}} \cite{fasterrcnn} & 89.40 &81.81 &47.28 &67.44& 73.96 &73.12 &85.03 &90.90& 85.15& 84.90& 56.60& 64.77 &64.70 &70.28 &62.22 &73.17 \\
			R3Det~{\color{gray}{\tiny [AAAI21]}} \cite{r3det}  & 88.76 & 83.09 & 50.91 & 67.27 & 76.23 & 80.39 & 86.72 & 90.78 & 84.68 & 83.24 & 61.98 & 61.35 & 66.91 & 70.63 & 53.94 & 73.79 \\
			GWD~{\color{gray}{\tiny [ICML21]}} \cite{gwd} & 88.82 & 82.94 & 55.63 & 72.75 & 78.52 & 83.10 & 87.46 & 90.21 & 86.36 & 85.44 & 64.70& 61.41 & 73.46 & 76.94 & 57.38 & 76.34 \\
			KLD~{\color{gray}{\tiny [NIPS21]}} \cite{kld}  & 88.90 & 84.17 & 55.80 & 69.35 & 78.72 & 84.08 & 87.00 & 89.75 & 84.32 & 85.73 & 64.74 & 61.80 & 76.62 & 78.49 & 70.89 &77.36 \\
			S2ANet~{\color{gray}{\tiny [TGRS21]}} \cite{s2anet}&89.11& 82.84& 48.37&71.11&78.11&78.39&87.25&90.83&84.90&85.64&60.36&62.60&65.26&69.13&57.94&74.12\\
			RoI Trans.~{\color{gray}{\tiny [CVPR19]}} \cite{roitrans} & 89.01 & 77.48 & 51.64 & 72.07 & 74.43 & 77.55 & 87.76 & 90.81 & 79.71 & 85.27 & 58.36 & 64.11 & 76.50 & 71.99 & 54.06 &  74.05\\
			ReDet~{\color{gray}{\tiny [CVPR21]}} \cite{redet} & 88.79 & 82.64 & 53.97 & 74.00 & 78.13 & 84.06 & 88.04 & 90.89 & 87.78 & 85.75 & 61.76 & 60.39 & 75.96 & 68.07 & 63.59 & 76.25 \\
			O-RCNN ~{\color{gray}{\tiny [IJCV24]}}\cite{orcnn}  & 89.46 & 82.12 & 54.78 & 70.86 & 78.93 & 83.00 & 88.20 & 90.90 & 87.50 & 84.68 & 63.97 & 67.69 & 74.94 & 68.84 & 52.28 & 75.87 \\
			OAN ~{\color{gray}{\tiny [SCIS24]}}\cite{oan}  & 89.37 & 82.78 & 54.33 & 71.80 & 78.93 & 83.03 & 88.22 & 90.90 & 87.57 & 84.75 & 62.65 & 65.61 & 74.35 & 69.42 & 56.57 & 76.02 \\
			ARC~{\color{gray}{\tiny [ICCV23]}} \cite{arc} & 89.40 & 82.48 & 55.33 & 73.88 & 79.37 & 84.05 & 88.06 & 90.90 & 86.44 & 84.83 & 63.63 & 70.32 & 74.29 & 71.91 & 65.43 & 77.35 \\
			GRA~{\color{gray}{\tiny [ECCV24]}} \cite{gra}  & 89.27 & 81.71 & 53.44 & 74.18 & 80.02 & 85.08 & 87.97 & 90.90 & 86.08 & 85.52 & 66.93 & 68.37 & 74.20 & 72.58 & 68.48 & 77.65   \\
			LSKNet~{\color{gray}{\tiny [IJCV24]}} \cite{lsknet}  & 89.66 & 85.52 & 57.72 & 75.70 & 74.95 & 78.69 & 88.24 & 90.88 & 86.79 & 86.38 & 66.92 & 63.77 & 77.77 & 74.47 & 64.82 & 77.49 \\
			MutDet~{\color{gray}{\tiny [ECCV24]}} \cite{mutdet}  & 87.30 & 78.70 & 51.30 & 68.50 & 78.90 & 81.60 & 88.10 & 90.70 & 79.90 & 83.70 & 58.00 & 61.80 & 76.50 & 72.10 & 60.80 & 74.50 \\
			PKINet~{\color{gray}{\tiny [CVPR24]}} \cite{pkinet}  & 89.72 & 84.20 & 55.81&77.63&80.25 & 84.45&88.12 & 90.88 & 87.57 & 86.07 & 66.86 & 70.23 & 77.47 & 73.62 & 62.94 & 78.39 \\
			ABFL~{\color{gray}{\tiny [TGRS24]}} \cite{abfl} & 89.05 & 83.09 & 48.20 & 63.38 & 79.06 & 77.48 & 86.02 & 90.89 & 82.24 & 84.60 & 56.66 & 66.13 & 64.75 & 69.82 & 54.33 & 73.01 \\
			DFDet~{\color{gray}{\tiny [TGRS24]}} \cite{dfdet} & 89.41 & 82.42 & 49.93 & 70.63 & 79.57 & 79.02 & 87.22 & 90.91 & 82.80 & 84.49 & 62.05 & 64.26 & 72.30 & 72.90 & 58.29 & 75.08 \\
			FAA-Det~{\color{gray}{\tiny [TGRS24]}} \cite{faadet} & 88.86 & 83.07 & 49.63 & 68.44 & 79.95 & 81.31 & 87.76 & 90.90 & 84.95 & 84.99 & 60.84 & 67.63 & 73.92 & 72.31 & 58.66 & 75.56 \\
			BGHR~{\color{gray}{\tiny [AAAI25]}} \cite{bghr} & 88.21 & 75.65 & 42.83 & 60.17 & 79.39 & 74.99&85.76 & 90.86 & 83.94 & 85.34 & 56.77 & 65.90& 60.18 & 72.45 & 49.11 & 71.44 \\
			ReDiffDet~{\color{gray}{\tiny [CVPR25]}} \cite{rediffdet} & 85.45 & 77.84 & 50.39 & 71.63 & 80.90 & 84.85 & 88.77 & 90.88 & 87.00 & 86.08 & 63.30 & 63.43 & 76.01 & 76.03 & 60.16 & 76.18 \\
			CR-HLDet~{\color{gray}{\tiny [TGRS25]}} \cite{crhldet} & 89.77 & 85.83 & 57.17 & 76.07 & 79.89 & 84.49 & 88.41 & 90.87 & 86.07 & 85.30 & 67.83 & 66.45 & 76.57 & 72.25 & 69.65 & 78.44 \\
			S-RCNN*~{\color{gray}{\tiny [AAAI26]}} \cite{striprcnn}  & 89.56 & 83.86 & 53.65 & 76.27 & 79.31 & 84.93 & 88.24 & 90.89 & 87.69 & 85.88 & 66.15 & 68.11 & 75.73 & 73.32 & 67.79&78.09 \\
			\midrule
			O-RCNN + Our FASA  & 89.26 & 81.09 & 53.65 & 75.48 & 78.78 & 83.38 & 88.41 & 90.90 & 87.49 & 85.86 & 67.42 & 65.60 & 74.93 & 70.14 & 57.12 & 76.63 \\
			LSKNet + Our FASA & 89.84 & 84.76 & 54.22 & 80.75 & 78.83 & 85.14 & 88.54 & 90.88 & 88.07 & 86.64 & 64.70 & 65.68 & 76.86 & 78.23 & 65.85 & \underline{78.60} \\
			S-RCNN + Our FASA & 89.93 & 83.92 & 54.20 & 78.48 & 79.85 & 85.48 & 88.38 & 90.84 & 87.65 & 86.98 & 63.68 & 66.04 & 76.27 & 73.65 & 74.02 & \textbf{78.62} \\
			\bottomrule
	\end{tabular}}
	\begin{minipage}{\linewidth}
		\vspace{1mm}
		\footnotesize * means retrained on our devices.
	\end{minipage}
\end{table*}
	
\subsection{Experimental Settings}
\subsubsection{Datasets}
We conduct our experiments on four popular remote sensing object detection datasets.
	
\textbf{DOTA-v1.0}~\cite{dota} is a widely used large-scale dataset for oriented object detection in remote sensing. It contains 2,806 high-resolution images and 188,282 instances across 15 common categories. The instances in these images exhibit diverse scales, arbitrary orientations, and complex visual appearances. The entire dataset is divided into 1,411, 458, and 937 images for the \texttt{train}, \texttt{val}, and \texttt{test} sets, respectively.
	
\textbf{DOTA-v1.5}~\cite{dota} is an extended version of DOTA-v1.0~\cite{dota}, originally released for the DOAI Challenge 2019. While it uses the same 2,806 images, it provides significantly denser annotations with 403,318 instances and 16 categories. This includes refined vehicle annotations and a new category named \texttt{Container Crane} (CC). Moreover, this version introduces a substantial number of minuscule instances (less than 10 pixels), which effectively evaluates the robustness of the detector against extreme scale variations.
	
\textbf{DIOR-R}~\cite{dior} is an extended version of the DIOR dataset re-annotated with oriented bounding boxes for remote sensing object detection. It consists of 23,463 images, 192,472 instances and 20 categories. The images are evenly distributed across diverse scenes and are split into 5,862, 5,863, and 11,738 for \texttt{train}, \texttt{val} and \texttt{test} sets, respectively.

\textbf{HRSC2016}~\cite{hrsc2016} is a dataset constructed for ship detection in high-resolution remote sensing imagery, which consists of 1,061 images and 2,976 ship instances. Every instance is annotated by a horizontal bounding box with an orientation angle.  The images are split into 436, 181 and 444 for \texttt{train}, \texttt{val} and \texttt{test} sets, respectively.
	
\subsubsection{Metrics}
Following previous works~\cite{orcnn,lsknet,pkinet,striprcnn,faa}, we employ the mean Average Precision (mAP) in DOTA~\cite{dota} style as our evaluation metrics for DOTA-v1.0~\cite{dota}, DOTA-v1.5~\cite{dota} and DIOR-R~\cite{dior} datasets. For HRSC2016~\cite{hrsc2016} dataset, we employ AP50, AP75 and mAP in COCO~\cite{coco} style as our evaluation metrics.
	
\subsubsection{Evaluated Methods}
We evaluate our approach across several representative detectors to demonstrate its effectiveness. For fully supervised detection, we select Oriented R-CNN~\cite{orcnn}, LSKNet~\cite{lsknet}, and Strip R-CNN~\cite{striprcnn}. For point-supervised detection, we adopt Point2RBox-v2~\cite{p2rboxv2}.
	
\subsubsection{Implementation details}
All the experiments are implemented under the MMRotate~\cite{zhou2022mmrotate} toolbox developed by OpenMMLab. For fully supervised methods, following previous works~\cite{orcnn,lsknet,pkinet,striprcnn,faa}, for DOTA-v1.0~\cite{dota} and DOTA-v1.5~\cite{dota}, the input size is $1024 \times 1024$. For DIOR-R~\cite{dior} and HRSC2016~\cite{hrsc2016}, the input size is $800 \times 800$. For DIOR-R~\cite{dior} and the two DOTA~\cite{dota} datasets, training is conducted for 12 epochs on \texttt{trainval} set and the final checkpoints are evaluated on \texttt{test} set. For DOTA~\cite{dota} datasets, the outputs of evaluation are submitted to the official website for results. For HRSC2016~\cite{hrsc2016}, training is conducted for 36 epochs and the final checkpoint is used for testing. During the training process, we use AdamW~\cite{adamw} as the optimizer with the weight decay set to 0.05. With a batch size of 2, the initial learning rate is set to 0.0004 for HRSC2016~\cite{hrsc2016} and 0.0001 for the other three datasets. All training and testing are performed on a single Tesla V100 with 32GB memory. For point-supervised methods, the implementation details are the same as Point2RBox-v2~\cite{p2rboxv2}, and the training and testing are conducted on a single RTX 2080Ti.
	
\begin{table*}[t]
	\centering
	\caption{Comparisons with state-of-the-art methods on DOTA-v1.5~\cite{dota} dataset with single scale training and testing. The best and second-best mAP results are highlighted in \textbf{bold} and \underline{underline}, respectively.}
	\label{tab:dota15}
	\setlength{\tabcolsep}{1.5mm}
	\resizebox{\linewidth}{!}{%
		\begin{tabular}{l|cccccccccccccccc|c}
			\toprule
			Method & PL & BD & BR & GTF & SV & LV & SH & TC & BC & ST & SBF & RA & HA & SP & HC & CC & mAP \\ 
			\midrule
			RetinaNet-O~{\color{gray}{\tiny [CVPR17]}}\cite{retinanet} & 71.43 &77.64& 42.12 &64.65& 44.53 &56.79 &73.31 &90.84 &76.02 &59.96 &46.95& 69.24& 59.65 &64.52 &48.06 &0.83 &59.16 \\
			R. F-RCNN~{\color{gray}{\tiny [PAMI17]}} \cite{fasterrcnn}  & 71.89 &74.47& 44.45 &59.87 &51.28 &68.98 &79.37 &90.78& 77.38& 67.50 &47.75 &69.72 &61.22 &65.28 &60.47 &1.54& 62.00 \\
			Mask R-CNN~{\color{gray}{\tiny [CVPR17]}} \cite{maskrcnn}  & 76.84& 73.51& 49.90& 57.80& 51.31& 71.34& 79.75& 90.46& 74.21& 66.07 &46.21& 70.61 &63.07& 64.46 &57.81& 9.42 &62.67 \\
			HTC~{\color{gray}{\tiny [CVPR19]}} \cite{htc} & 77.80 &73.67& 51.40& 63.99& 51.54& 73.31& 80.31& 90.48 &75.12 &67.34 &48.51 &70.63 &64.84 &64.48 &55.87 &5.15& 63.40 \\
			RoI Trans.~{\color{gray}{\tiny [CVPR19]}} \cite{roitrans} & 71.70& 82.70& 53.00 &71.50& 51.30 &74.60 &80.60 &90.40 &78.00 &68.30 &53.10 &73.40 &73.90 &65.60& 56.90 &3.00 & 65.50\\
			O-RCNN*~{\color{gray}{\tiny [IJCV24]}} \cite{orcnn}  & 79.68&81.72 & 53.36 & 72.17 & 52.26 & 76.47 & 81.00 & 90.86 & 78.93 & 68.18 & 65.05 & 72.17 &67.68& 65.23 & 56.11 & 7.42 & 66.77 \\
			ReDet~{\color{gray}{\tiny [CVPR21]}} \cite{redet}  & 79.20 &82.81& 51.92 &71.41 &52.38 &75.73 &80.92 &90.83 &75.81 &68.64 &49.29 &72.03 &73.36 &70.55 &63.33 &11.53 &66.86 \\
			S-RCNN*~{\color{gray}{\tiny [AAAI26]}} \cite{striprcnn}  & 80.31 & 82.24 & 53.91 & 76.61 & 52.39 & 81.55 & 87.82 & 90.89 & 82.44 & 66.32 & 61.58 & 73.27 & 75.04 & 65.84 & 73.42&13.85&69.84 \\
			LSKNet*~{\color{gray}{\tiny [IJCV24]}}  \cite{lsknet} &  72.05 &84.94& 55.41& 74.93& 52.42& 77.45& 81.17 &90.85 &79.44 &69.00 &62.10 &73.72& 77.49 &75.29 &55.81 &42.19 &70.26 \\
			PKINet~{\color{gray}{\tiny [CVPR24]}} \cite{pkinet} & 80.31 &85.00& 55.61& 74.38 &52.41& 76.85 &88.38 &90.87 &79.04 &68.78& 67.47& 72.45 &76.24 &74.53 &64.07 &37.13 &71.47 \\
			\midrule
			O-RCNN + Our FASA  & 80.26 & 81.35 & 51.85 & 71.33 & 52.23 & 76.95 & 86.65 & 90.86 & 83.09 & 68.69 & 63.13 & 75.03 & 72.24 & 64.67 & 59.37 & 32.54 & 69.39 \\
			S-RCNN + Our FASA & 80.10 & 81.69 & 54.60 & 74.27 & 52.41 & 81.33 & 88.37 & 90.88 & 85.35 & 69.27 & 64.16 & 74.87 & 74.20 & 73.22 & 73.67 & 28.26 & \underline{71.67} \\
			LSKNet + Our FASA & 80.82 & 81.51 & 54.76 & 77.09 & 52.69 & 81.63 & 88.64 & 90.87 & 83.24 & 69.29 & 63.57 & 72.44 & 74.85 & 73.40 & 73.53 & 31.37 & \textbf{71.86}  \\
			\bottomrule
		\end{tabular}%
	}
	\begin{minipage}{\linewidth}
		\vspace{1mm}
		\footnotesize \textbf{Note:} Fewer methods are listed for DOTA-v1.5 than for DOTA-v1.0 because several prior methods only report DOTA-v1.0 results.
		
		\footnotesize * means retrained on our devices.
	\end{minipage}
\end{table*}
	
\subsection{Main Results}
	
We integrate our FASA into the standard FPN~\cite{fpn} feature-fusion pathway of the Oriented R-CNN \cite{orcnn} framework. Specifically, we apply this plug-in modification across three representative backbones on the mentioned datasets. Among these methods, ResNet50~\cite{resnet} is a widely used general-purpose backbone. LSKNet-S~\cite{lsknet} and StripNet-S~\cite{striprcnn} are recent remote sensing backbones with strong performance in oriented object detection. By upgrading the FPN~\cite{fpn} across these diverse backbones, we aim to examine whether FASA is effective across different feature extractors.
	
\subsubsection{Results on DOTA-v1.0}
As reported in \cref{tab:dota}, we choose ResNet50 \cite{resnet}, LSKNet-S \cite{lsknet} and StripNet-S \cite{striprcnn} as the backbone, and integrate our FASA into the FPN~\cite{fpn} feature-fusion pathway. Based on these models, our methods achieve consistent improvements of +0.76\%, +1.11\% and +0.53\% on mAP, respectively. And our StripNet-S variant achieves 78.62\% mAP, surpassing the previous state-of-the-art method CR-HLDet~\cite{crhldet}.

\subsubsection{Results on DOTA-v1.5}
Similarly, we choose ResNet50 \cite{resnet}, LSKNet-S \cite{lsknet} and StripNet-S \cite{striprcnn} as the backbone, and integrate our FASA into the FPN~\cite{fpn} feature-fusion pathway. As shown in \cref{tab:dota15}, based on these models, our methods achieve mAPs of 69.39\%, 71.86\% and 71.67\%, with the increase of 2.62\%, 1.60\% and 1.83\% on each model. And our LSKNet-S \cite{lsknet} variant achieves 71.86\% mAP, surpassing the previous state-of-the-art method PKINet \cite{pkinet}.

\begin{table}[t]
	\centering
	\caption{Comparisons with three representative methods on the DIOR-R~\cite{dior} dataset. The mAP is reported in DOTA~\cite{dota} style.}
	\label{tab:dior_results}
	\setlength{\tabcolsep}{3mm}
	\resizebox{\linewidth}{!}{%
		\begin{tabular}{l l l l}
			\toprule
			Method & O-RCNN~\cite{orcnn} & LSKNet~\cite{lsknet} & S-RCNN~\cite{striprcnn} \\
			\midrule
			Baseline & 63.34 & 68.57 & 66.79 \\
			\rowcolor{gray!20}
			+ Our FASA & \textbf{65.25 (+1.91)} & \textbf{69.72 (+1.15)} & \textbf{68.10 (+1.31)} \\
			\bottomrule
		\end{tabular}%
	}
\end{table}

\subsubsection{Results on DIOR-R}
As shown in \cref{tab:dior_results}, we integrate our FASA into the FPN~\cite{fpn} of three representative fully supervised detectors: Oriented R-CNN \cite{orcnn}, LSKNet \cite{lsknet}, and Strip R-CNN \cite{striprcnn}. Based on these models, our method consistently improves the detection performance on the DIOR-R~\cite{dior} dataset. Specifically, our method achieves mAP of 65.25\%, 69.72\%, and 68.10\%, bringing improvements of 1.91\%, 1.15\%, and 1.31\% for each model, respectively.

\subsubsection{Results on HRSC2016}
As shown in \cref{tab:hrsc_results}, we integrate our FASA into the FPN~\cite{fpn} of three representative oriented object detectors: Oriented R-CNN~\cite{orcnn}, LSKNet~\cite{lsknet} and Strip R-CNN~\cite{striprcnn}. Following these works, we report the AP50 within the evaluation protocols of PASCAL VOC2007~\cite{voc07} and VOC2012~\cite{voc12}. Moreover, to compare the detection performance of the model under stricter criteria, we also report the AP75 as well as mAP results of COCO~\cite{coco} style. Under the VOC2007~\cite{voc07} metric, our method consistently improves performance across all the three methods, achieving mAP gains of 2.64\%, 2.94\% and 3.32\%, respectively. Under the VOC2012~\cite{voc12} metric, our approach boosts mAP by 3.21\% for Oriented R-CNN~\cite{orcnn}, 1.88\% for LSKNet~\cite{lsknet}, and 2.23\% for Strip R-CNN~\cite{striprcnn} as well.

\begin{table*}[t]
	\centering
	\caption{Comparisons with three representative state-of-the-art methods on the HRSC2016~\cite{hrsc2016} dataset. APs are evaluated using PASCAL VOC2007~\cite{voc07}/VOC2012~\cite{voc12} metrics, and mAPs are reported in COCO~\cite{coco} style. The Params and FLOPs are calculated with the MMRotate~\cite{zhou2022mmrotate} toolbox.}
	\label{tab:hrsc_results}
	\setlength{\tabcolsep}{3.5mm}
	\resizebox{\linewidth}{!}{%
		\begin{tabular}{l c c c c c c c c c}
			\toprule
			\multirow{2}{*}{Method} & \multirow{2}{*}{Input Shape} & \multirow{2}{*}{\#Params$\downarrow$} & \multirow{2}{*}{\#FLOPs$\downarrow$} & \multicolumn{3}{c}{HRSC2016 VOC07} & \multicolumn{3}{c}{HRSC2016 VOC12} \\
			\cmidrule(lr){5-7} \cmidrule(lr){8-10}
			& & & & AP50$\uparrow$ & AP75$\uparrow$ & mAP$\uparrow$ & AP50$\uparrow$ & AP75$\uparrow$ & mAP$\uparrow$ \\
			\midrule
			O-RCNN~\cite{orcnn} & $800 \times 800$  & 41.13M & 134.46G & 89.6 & 79.9 & 66.39 & 95.8 & 85.5 & 68.64 \\
			\rowcolor{gray!20} + Our FASA & $800 \times 800$ & 46.57M & 159.68G & 90.2 & 88.5 & \textbf{69.03} & 97.4 & 89.2 & \textbf{71.85} \\
			\midrule
			LSKNet~\cite{lsknet} & $800 \times 800$ & 30.96M & 111.42G & 90.2 & 87.9 & 68.78 & 97.8 & 89.2 & 72.37 \\
			\rowcolor{gray!20} + Our FASA & $800 \times 800$ & 33.45M & 129.00G & 90.6 & 90.0 & \textbf{71.72} & 98.5 & 92.3 & \textbf{74.25} \\
			\midrule
			S-RCNN~\cite{striprcnn} & $800 \times 800$ & 45.12M & 157.19G & 89.5 & 78.8 & 69.18 & 97.7 & 87.6 & 72.56 \\
			\rowcolor{gray!20} + Our FASA & $800 \times 800$ & 47.61M & 174.76G & 90.5 & 89.1 & \textbf{72.50} & 98.2 & 90.7 & \textbf{74.79} \\
			\bottomrule
		\end{tabular}%
	}
\end{table*}

\subsection{Point-Supervised Results}
	
In oriented object detection, fully supervised methods typically rely on precise rotated bounding box (RBox) annotations to achieve optimal performance~\cite{dota,zongshu1,zongshu2}. However, acquiring such fine-grained labels is notoriously labor-intensive and expensive. For instance, annotating a single RBox is approximately 104.8\% more costly than annotating a simple point~\cite{p2rbox,p2rboxv2}. This stark contrast in labeling cost highlights the practical value of utilizing coarser point labels for weakly supervised detection. Therefore, beyond fully supervised settings, we evaluate our proposed FASA strategy under point-supervised paradigms to further verify its task generalizability.
	
\begin{table}[t]
	\centering
	\caption{COCO~\cite{coco} style AP50 of point supervised method across the four datasets.}
	\label{tab:point}
	\setlength{\tabcolsep}{1.5mm}
	\resizebox{\linewidth}{!}{%
		\begin{tabular}{l l l l l}
			\toprule
			Dataset & DOTA1.0$\uparrow$ & DOTA1.5$\uparrow$ & DIOR-R$\uparrow$ & HRSC$\uparrow$ \\
			\midrule
			P2RB-v2~\cite{p2rboxv2} & 49.14 & 39.45 & 34.7 & 82.7 \\
			\rowcolor{gray!20} + Our FASA & \textbf{51.04 (+1.90)} & \textbf{41.29 (+1.84)} & \textbf{36.4 (+1.7)} & \textbf{85.8 (+3.1)} \\
			\bottomrule
		\end{tabular}%
	}
\end{table}
	
We select the state-of-the-art Point2RBox-v2~\cite{p2rboxv2} as our baseline and integrate FASA into its architecture. As shown in \cref{tab:point}, applying FASA yields consistent AP50 improvements across all four datasets. Specifically, our approach brings performance gains of 1.90\%, 1.84\%, 1.70\% and 3.10\% on the DOTA-v1.0~\cite{dota}, DOTA-v1.5~\cite{dota}, DIOR-R~\cite{dior} and HRSC2016~\cite{hrsc2016} datasets, respectively. These results show that FASA can also benefit point-supervised methods.

\subsection{Comparison with Feature-Fusion Alternatives}

To examine whether the improvement is specific to the proposed FASA rather than a generic feature-fusion replacement, we compare FASA with representative feature-fusion and upsampling alternatives under the same baseline setting, including PANet~\cite{panet}, CARAFE~\cite{carafe}, DySample~\cite{dysample}, FaPN~\cite{fapn}, FreqFusion~\cite{chen2024freqfusion}, and FAAFusion~\cite{faa}. As shown in \cref{tab:neck_compare}, FASA achieves the best mAP on DOTA-v1.0~\cite{dota}, DOTA-v1.5~\cite{dota}, HRSC2016~\cite{hrsc2016} and DIOR-R~\cite{dior}. This supports the claim that explicitly aligning shallow high-frequency details and filtering background high-frequency interference is more suitable for FPN-based remote sensing detection than generic feature-fusion replacement alone.

\begin{table}[t]
	\centering
	\caption{Comparison with representative feature-fusion alternatives. All methods are evaluated under the same baseline setting, using Oriented R-CNN \cite{orcnn} as the detector and ResNet-50 \cite{resnet} as the backbone. For DOTA \cite{dota} datasets and DIOR-R \cite{dior}, the mAPs are reported in DOTA \cite{dota} style. For HRSC2016 \cite{hrsc2016}, the mAP is reported in COCO \cite{coco} style with PASCAL VOC2007 \cite{voc07} metric.}
	\label{tab:neck_compare}
	\setlength{\tabcolsep}{2.5pt}
	\resizebox{\linewidth}{!}{
		\begin{tabular}{l c c c c }
			\toprule
			Method & DOTA-v1.0$\uparrow$ & DOTA-v1.5$\uparrow$ & HRSC$\uparrow$ & DIOR-R$\uparrow$ \\
			\midrule
			Baseline & 75.87 & 66.77 & 66.39 & 63.34 \\
			\midrule
			PANet~{\color{gray}{\tiny [CVPR18]}} \cite{panet} & 75.98 & 66.31 & 68.87 & 64.28 \\
			CARAFE~{\color{gray}{\tiny [ICCV19]}} \cite{carafe} & 76.33 & 67.49 & 65.16 & 64.74 \\
			DySample~{\color{gray}{\tiny [ICCV23]}} \cite{dysample} & 76.13 & 67.63 & 65.09 & 64.32 \\
			FaPN~{\color{gray}{\tiny [ICCV21]}} \cite{fapn} & 76.14 & 67.88 & 64.77 & 64.53 \\
			FreqFusion~{\color{gray}{\tiny [TPAMI24]}} \cite{chen2024freqfusion} & 76.23 & 67.28 & 65.72 & 64.88 \\
			FAAFusion~{\color{gray}{\tiny [CVPR26]}} \cite{faa} & 76.45 & 68.91 & 68.74 & 64.64 \\
			\rowcolor{gray!20}
			Our FASA & \textbf{76.63} & \textbf{69.39} & \textbf{69.03} & \textbf{65.25} \\
			\bottomrule
		\end{tabular}
	}
\end{table}

\subsection{Detection Result Visualization}

\begin{figure*}[!t]
	\centering
	\begin{minipage}{0.02\linewidth}
		\centering
		\rotatebox{90}{\small Standard FPN}
	\end{minipage}\hfill%
	\begin{minipage}{0.98\linewidth}
		\includegraphics[width=0.195\linewidth]{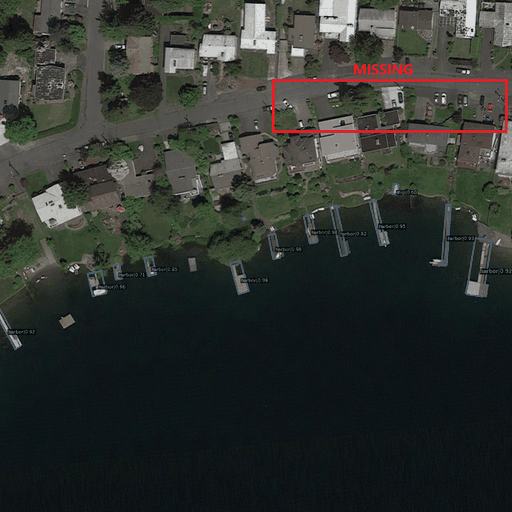}\hfill%
		\includegraphics[width=0.195\linewidth]{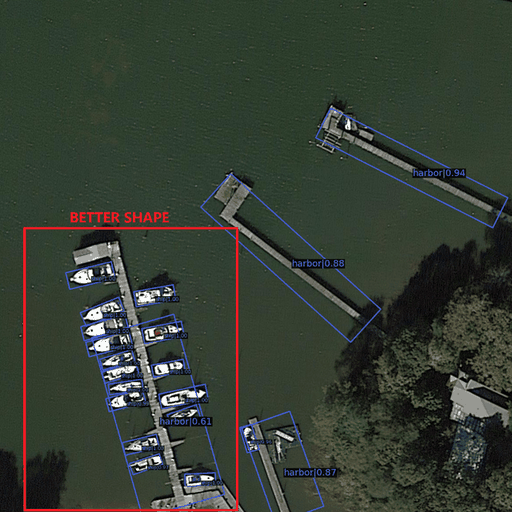}\hfill%
		\includegraphics[width=0.195\linewidth]{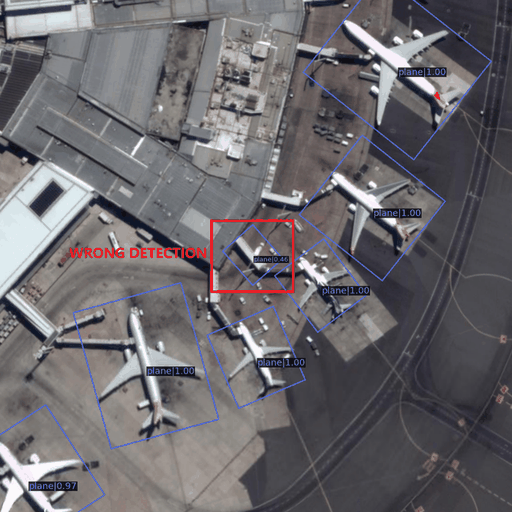}\hfill%
		\includegraphics[width=0.195\linewidth]{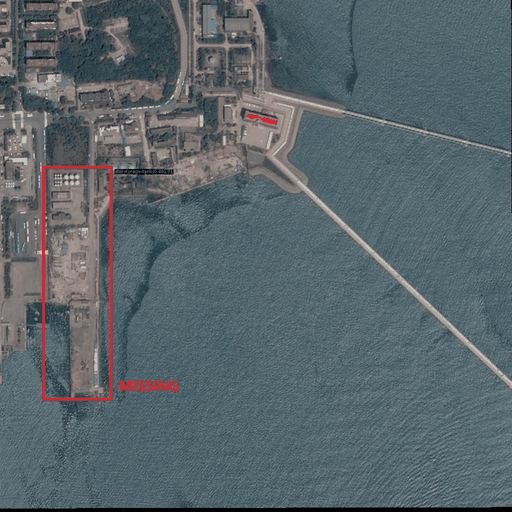}\hfill%
		\includegraphics[width=0.195\linewidth]{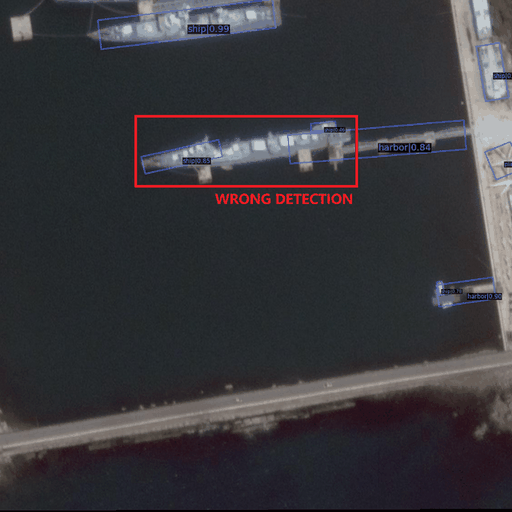}
	\end{minipage}
	
	\begin{minipage}{0.02\linewidth}
		\centering
		\rotatebox{90}{\small Our FASA}
	\end{minipage}\hfill%
	\begin{minipage}{0.98\linewidth}
		\includegraphics[width=0.195\linewidth]{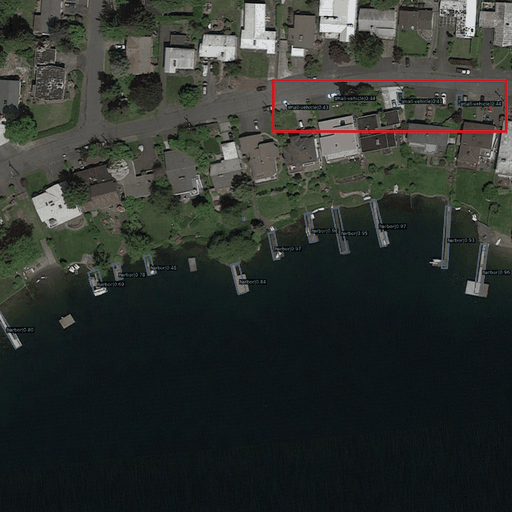}\hfill%
		\includegraphics[width=0.195\linewidth]{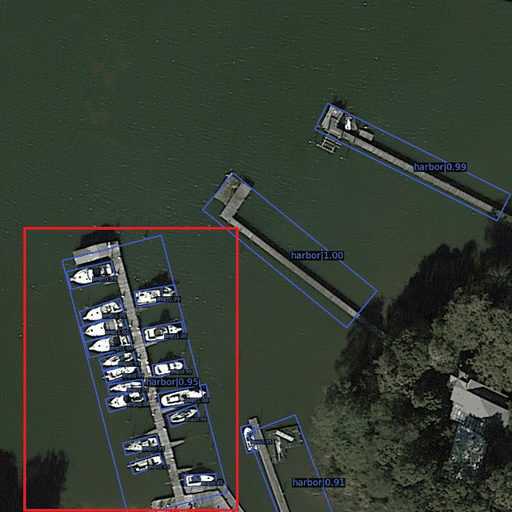}\hfill%
		\includegraphics[width=0.195\linewidth]{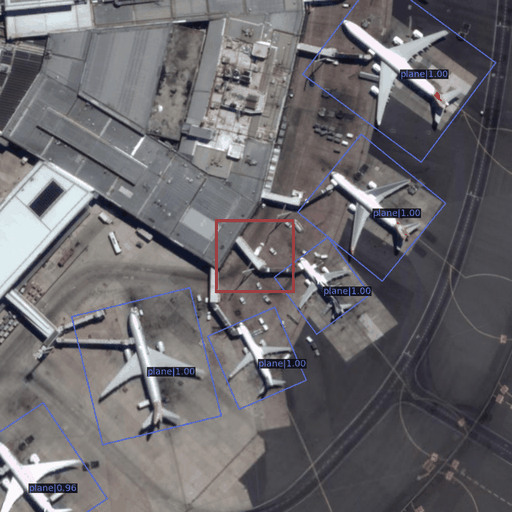}\hfill%
		\includegraphics[width=0.195\linewidth]{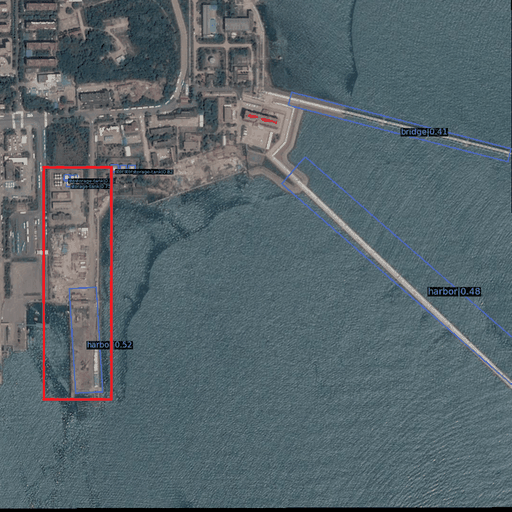}\hfill%
		\includegraphics[width=0.195\linewidth]{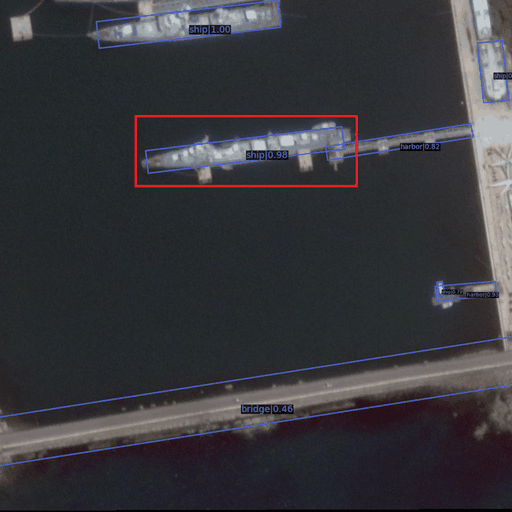}
	\end{minipage}
	
	\caption{\textbf{Detection result comparison between standard FPN and FASA.} The first row shows the predictions of the standard FPN, and the second row shows the predictions after integrating FASA. Blue rotated boxes denote detection results. Red annotations highlight representative regions where the standard FPN misses objects or produces less accurate localization. Compared with the standard FPN, FASA detects more weak and densely distributed objects and produces oriented boxes that better match object boundaries and directions, especially in complex aerial scenes with small vehicles, harbors, and elongated structures.}
	\label{fig:vis_det}
\end{figure*}

We further compare the final oriented detection results. As shown in \cref{fig:vis_det}, the standard FPN tends to miss weak objects in dense or low-contrast regions and sometimes produces boxes that are less consistent with the object boundaries and orientations. These errors are mainly observed around small vehicles, harbor objects, and elongated structures, where accurate high-frequency boundary cues are important for localization. In contrast, FASA detects more challenging instances and generates tighter oriented boxes. This qualitative comparison indicates that the proposed FASA not only improves intermediate feature responses, but also benefits the final detection results by preserving object-related boundaries and suppressing background interference.

\begin{table}[t]
	\centering
	\caption{Component ablation of FASA on DIOR-R~\cite{dior}. The Params and FLOPs are calculated with MMRotate~\cite{zhou2022mmrotate}.}
	\label{tab:ablation}
	\resizebox{\linewidth}{!}{%
		\begin{tabular}{c c c c c c}
			\toprule
			\makecell{DWA \\ module} & \makecell{Semantic \\ Gating} & \makecell{WGFR} & \#Params$\downarrow$ & \#FLOPs$\downarrow$ & mAP$\uparrow$ \\
			\midrule
			&   &   & 41.13M & 134.46G & 63.34 \\
			\ding{52} &   &   & 45.47M & 145.66G & 64.41 \\
			\ding{52} & \ding{52} &   & 45.52M & 155.88G & 64.69 \\
			\rowcolor{gray!20}
			\ding{52} & \ding{52} & \ding{52} & 46.57M & 159.68G & \textbf{65.25} \\
			\bottomrule
		\end{tabular}%
	}
\end{table}

\section{Discussion}

This section provides further analyses of FASA from module contribution, generalization, alignment behavior, semantic filtering, frequency-branch design, implementation choices, efficiency, and visualization. Unless otherwise specified, these ablation and analysis experiments are conducted on DIOR-R~\cite{dior} with Oriented R-CNN~\cite{orcnn} as the detector and ResNet50~\cite{resnet} as the backbone.

\subsection{Ablation Study}

We first evaluate the contribution of the three main components in FASA, including Deformable Wavelet Alignment (DWA), Semantic Gating, and WGFR. In the FPN top-down pathway, DWA aligns shallow wavelet-derived details, Semantic Gating filters background high-frequency responses before reconstruction, and WGFR adds adaptive frequency-aware reconstruction as a residual branch alongside standard interpolation. As shown in \cref{tab:ablation}, sequentially applying DWA, Semantic Gating, and WGFR improves the mAP from 63.34\% to 64.41\%, 64.69\%, and 65.25\%, respectively. These results indicate that the three modules provide complementary gains.

\begin{table}[t]
	\centering
	\caption{Generalization across different backbones and detector architectures on DOTA-v1.0~\cite{dota}.}
	\label{tab:generalization}
	\setlength{\tabcolsep}{12pt}
	\resizebox{\linewidth}{!}{%
		\begin{tabular}{l | c | c c}
			\toprule
			Detector & Backbone & Baseline & +FASA \\
			\midrule
			\multirow{6}{*}{O-RCNN \cite{orcnn}} & ResNet18\cite{resnet} & 74.11 & \textbf{75.11} \\
			& ResNet34\cite{resnet} & 75.10 & \textbf{75.81} \\
			& ResNet101\cite{resnet} & 75.30 & \textbf{75.92} \\
			& ARC-R50\cite{arc} & 77.35 & \textbf{77.52} \\
			& GRA-R50\cite{gra} & 77.65 & \textbf{77.91} \\
			& Swin-T\cite{swint} & 77.37 & \textbf{78.29} \\
			\midrule
			RoI Trans.~\cite{roitrans} & \multirow{4}{*}{ResNet50 \cite{resnet}} & 76.08 & \textbf{77.21} \\
			R3Det~\cite{r3det} & & 69.80 & \textbf{71.73} \\
			S2ANet~\cite{s2anet} & & 74.12 & \textbf{75.22} \\
			R. FCOS~\cite{fcos} & & 71.28 & \textbf{71.82} \\
			\bottomrule
		\end{tabular}%
	}
\end{table}

\subsection{Generalization Analysis}

We further evaluate whether the reported gains depend on a specific backbone or detection architecture. For consistency with prior work, these experiments are conducted on DOTA-v1.0~\cite{dota}. We first integrate FASA into Oriented R-CNN~\cite{orcnn} with different backbone designs, including ResNet18, ResNet34, ResNet101~\cite{resnet}, ARC-R50~\cite{arc}, GRA-R50~\cite{gra}, and Swin-T~\cite{swint}. These backbones cover lightweight CNNs, deeper CNNs, enhanced ResNet variants, and a transformer-based feature extractor. As shown in \cref{tab:generalization}, FASA consistently improves all tested backbones, indicating that the proposed frequency-aware feature-fusion enhancement is not tied to a specific feature extractor.

We then evaluate whether FASA can generalize across different oriented detection architectures. Besides Oriented R-CNN~\cite{orcnn}, we insert FASA into RoI Transformer~\cite{roitrans}, R3Det~\cite{r3det}, S2ANet~\cite{s2anet}, and Rotated FCOS~\cite{fcos} with ResNet50~\cite{resnet}. These detectors cover both two-stage and single-stage paradigms, including RoI-based detection, refined anchor-based detection, alignment-based single-stage detection, and anchor-free detection. As reported in \cref{tab:generalization}, FASA brings consistent improvements across all tested detector architectures, which shows that FASA provides a general FPN-level enhancement rather than an architecture-specific modification.

\begin{table}[t]
	\centering
	\caption{Ablation on pyramid levels with Oriented R-CNN~\cite{orcnn} and ResNet50~\cite{resnet} on DIOR-R~\cite{dior}. \ding{52} denotes FASA is applied at the corresponding top-down connection. The Params and FLOPs are calculated with MMRotate~\cite{zhou2022mmrotate}.}
	\label{tab:pyramid_level}
	\resizebox{\linewidth}{!}{%
		\begin{tabular}{c c c c c c}
			\toprule
			P3 $\rightarrow$ P2 & P4 $\rightarrow$ P3 & P5 $\rightarrow$ P4 & \#Params$\downarrow$ & \#FLOPs$\downarrow$ & mAP$\uparrow$ \\
			\midrule
			\ding{52} &  &  & 42.88M & 151.72G & 64.31 \\
			\ding{52} & \ding{52} &  & 44.13M & 157.50G & 64.91 \\
			\rowcolor{gray!20}
			\ding{52} & \ding{52} & \ding{52} & 46.57M & 159.68G & \textbf{65.25} \\
			\bottomrule
		\end{tabular}%
	}
\end{table}

\subsection{Pyramid Level Analysis}

FASA is applied within individual top-down connections of the FPN. To investigate whether all pyramid levels contribute equally, we selectively enable FASA at different connections. As shown in \cref{tab:pyramid_level}, applying FASA only at $P_3 \rightarrow P_2$ yields a clear improvement over the baseline (64.31\% \vs 63.34\% mAP). Extending FASA to two and three levels further raises the mAP to 64.91\% and 65.25\%, respectively. This suggests that injecting aligned and filtered high-frequency details is beneficial across the entire pyramid, with the strongest marginal gain at the highest-resolution level where boundary details are most important.

\begin{table}[t]
	\centering
	\caption{Ablation on the deformed branch in DWA with Oriented R-CNN~\cite{orcnn} and ResNet50~\cite{resnet} on DIOR-R~\cite{dior}. Except for the standard FPN baseline, all variants use the same frequency extraction, Semantic Gating, and WGFR.}
	\label{tab:dwa_ablation}
	\setlength{\tabcolsep}{4mm}
	\resizebox{\linewidth}{!}{
		\begin{tabular}{llc}
			\toprule
			Variant & Deformed Branch & mAP$\uparrow$ \\
			\midrule
			Standard FPN & -- & 63.34 \\
			DCN on Deep & Deep branch & 64.70 \\
			DCN on Both & Both branches & 64.94 \\
			\rowcolor{gray!20}
			DWA (Ours) & Shallow high-frequency branch & \textbf{65.25} \\
			\bottomrule
	\end{tabular}}
\end{table}

\subsection{Deformable Wavelet Alignment Analysis}

In our default DWA, the shallow high-frequency branch is the deformable sampling target, while the deep top-down branch provides semantic guidance for offset prediction. To analyze the deformed branch in DWA, we compare different DCN placements under the same experimental setting. Except for the standard FPN baseline, all variants keep the same high-frequency extraction, Semantic Gating, and WGFR, and differ only in where the deformable alignment operation is applied. As shown in \cref{tab:dwa_ablation}, applying DCN to the deep branch improves the baseline, but the gain remains limited. Applying DCN to both branches does not improve over aligning the shallow high-frequency branch alone. This indicates that the dominant cross-level mismatch is better addressed by calibrating the injected shallow high-frequency details rather than further deforming the deep semantic feature itself.

\begin{figure}[t]
	\centering
	\begin{minipage}{0.04\linewidth}
		\centering
		\rotatebox{90}{\scriptsize Objects}
	\end{minipage}\hfill%
	\begin{minipage}{0.96\linewidth}
		\includegraphics[width=0.181\linewidth]{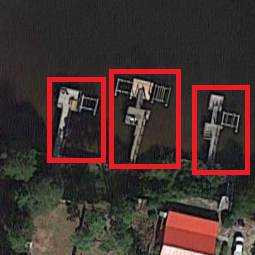}\hfill%
		\includegraphics[width=0.181\linewidth]{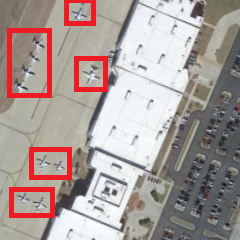}\hfill%
		\includegraphics[width=0.181\linewidth]{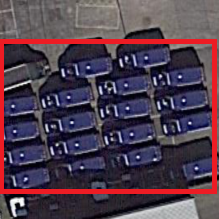}\hfill%
		\includegraphics[width=0.181\linewidth]{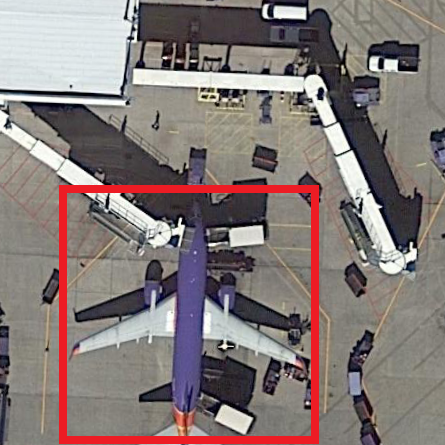}\hfill%
		\includegraphics[width=0.181\linewidth]{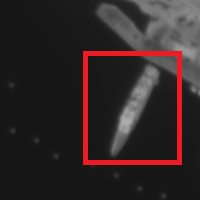}\hfill%
		\includegraphics[width=0.09\linewidth]{pic/space}
	\end{minipage}
	
	\begin{minipage}{0.04\linewidth}
		\centering
		\rotatebox{90}{\scriptsize w/o DWA}
	\end{minipage}\hfill%
	\begin{minipage}{0.96\linewidth}
		\includegraphics[width=0.181\linewidth]{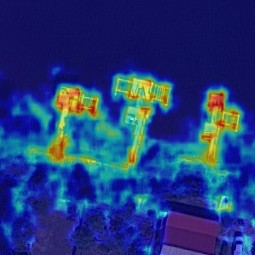}\hfill%
		\includegraphics[width=0.181\linewidth]{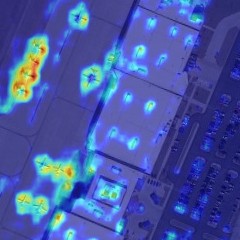}\hfill%
		\includegraphics[width=0.181\linewidth]{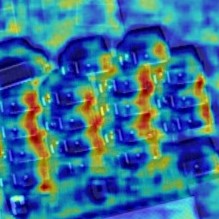}\hfill%
		\includegraphics[width=0.181\linewidth]{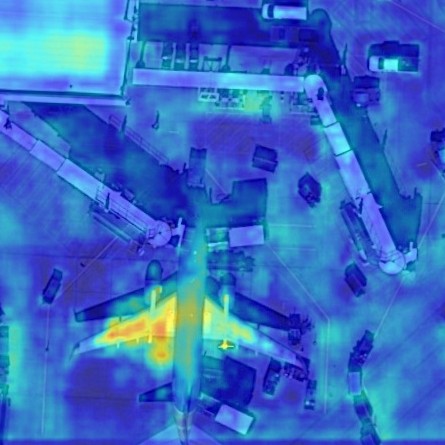}\hfill%
		\includegraphics[width=0.181\linewidth]{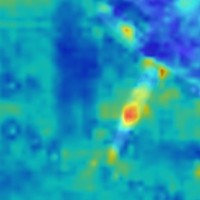}\hfill%
		\includegraphics[width=0.09\linewidth]{pic/bar80}
	\end{minipage}
	
	\begin{minipage}{0.04\linewidth}
		\centering
		\rotatebox{90}{\scriptsize w/ DWA}
	\end{minipage}\hfill%
	\begin{minipage}{0.96\linewidth}
		\includegraphics[width=0.181\linewidth]{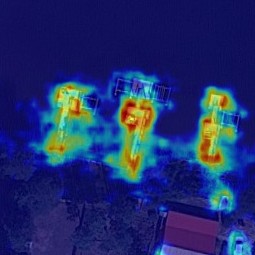}\hfill%
		\includegraphics[width=0.181\linewidth]{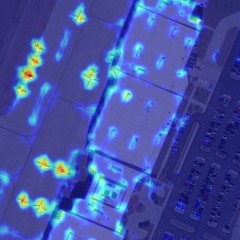}\hfill%
		\includegraphics[width=0.181\linewidth]{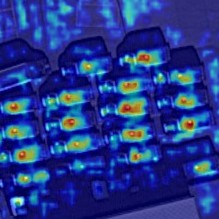}\hfill%
		\includegraphics[width=0.181\linewidth]{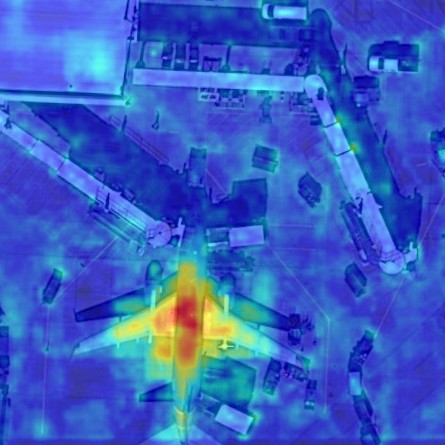}\hfill%
		\includegraphics[width=0.181\linewidth]{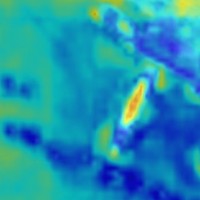}\hfill%
		\includegraphics[width=0.09\linewidth]{pic/bar80}
	\end{minipage}
	\caption{\textbf{Visualization of DWA.} DWA aligns high-frequency responses with object regions through deformable sampling.}
	\label{fig:dwa_vis}
\end{figure}

\subsection{Semantic Gating Analysis}

\begin{figure}[t]
	\centering
	\begin{minipage}{0.04\linewidth}
		\centering
		\rotatebox{90}{\scriptsize Objects}
	\end{minipage}\hfill%
	\begin{minipage}{0.96\linewidth}
		\includegraphics[width=0.181\linewidth]{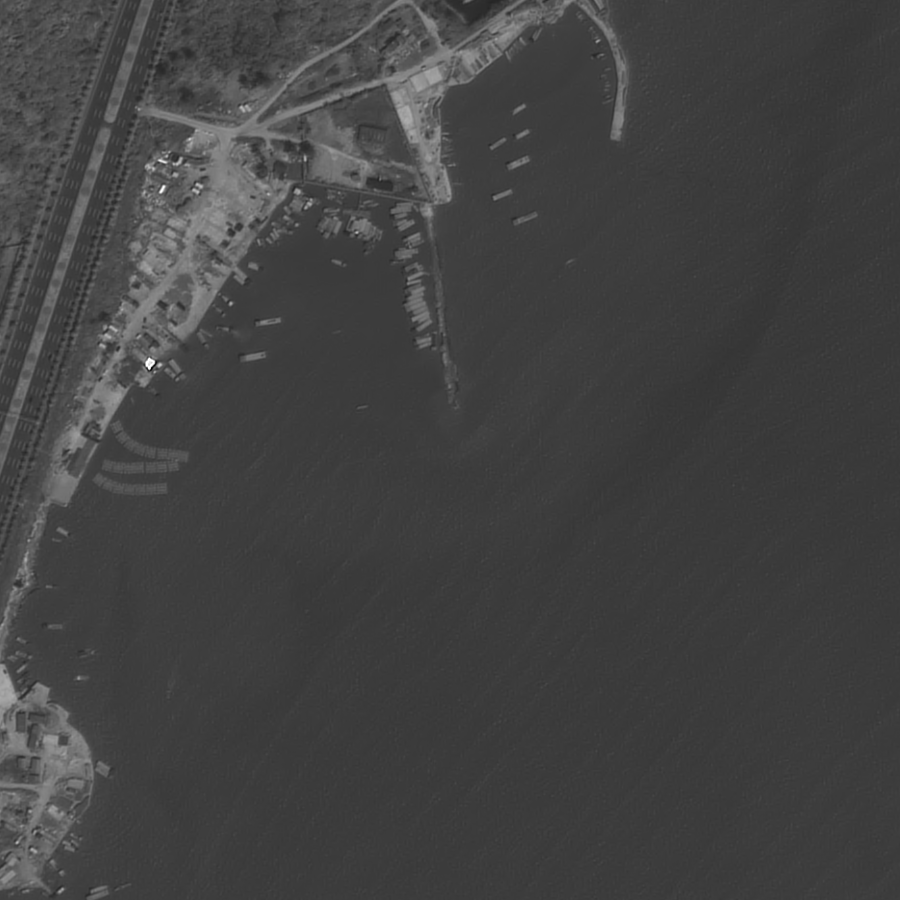}\hfill%
		\includegraphics[width=0.181\linewidth]{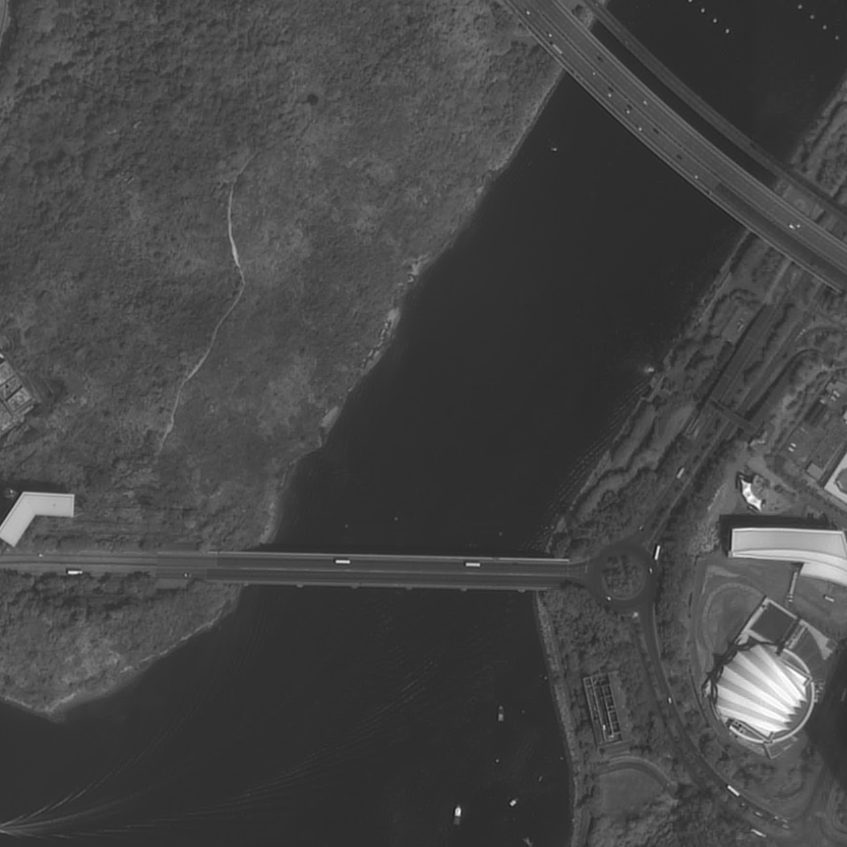}\hfill%
		\includegraphics[width=0.181\linewidth]{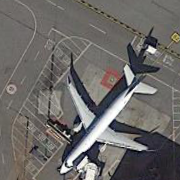}\hfill%
		\includegraphics[width=0.181\linewidth]{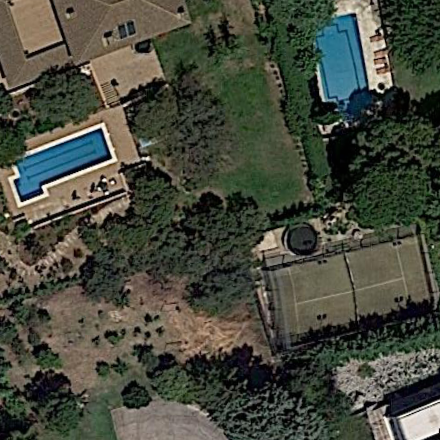}\hfill%
		\includegraphics[width=0.181\linewidth]{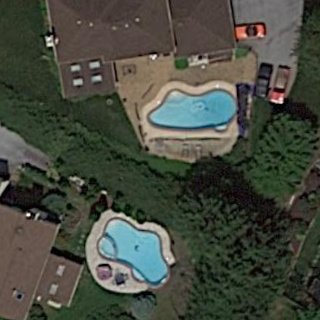}\hfill%
		\includegraphics[width=0.09\linewidth]{pic/space}
	\end{minipage}
	
	\begin{minipage}{0.04\linewidth}
		\centering
		\rotatebox{90}{\scriptsize w/o Gate}
	\end{minipage}\hfill%
	\begin{minipage}{0.96\linewidth}
		\includegraphics[width=0.181\linewidth]{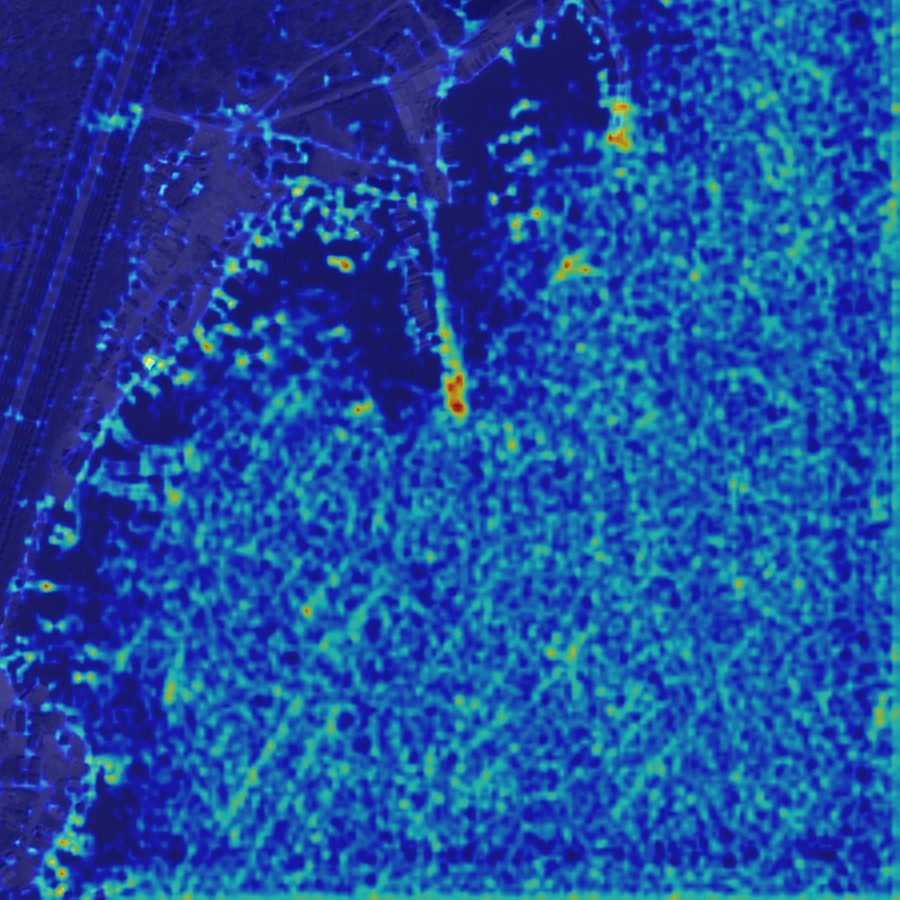}\hfill%
		\includegraphics[width=0.181\linewidth]{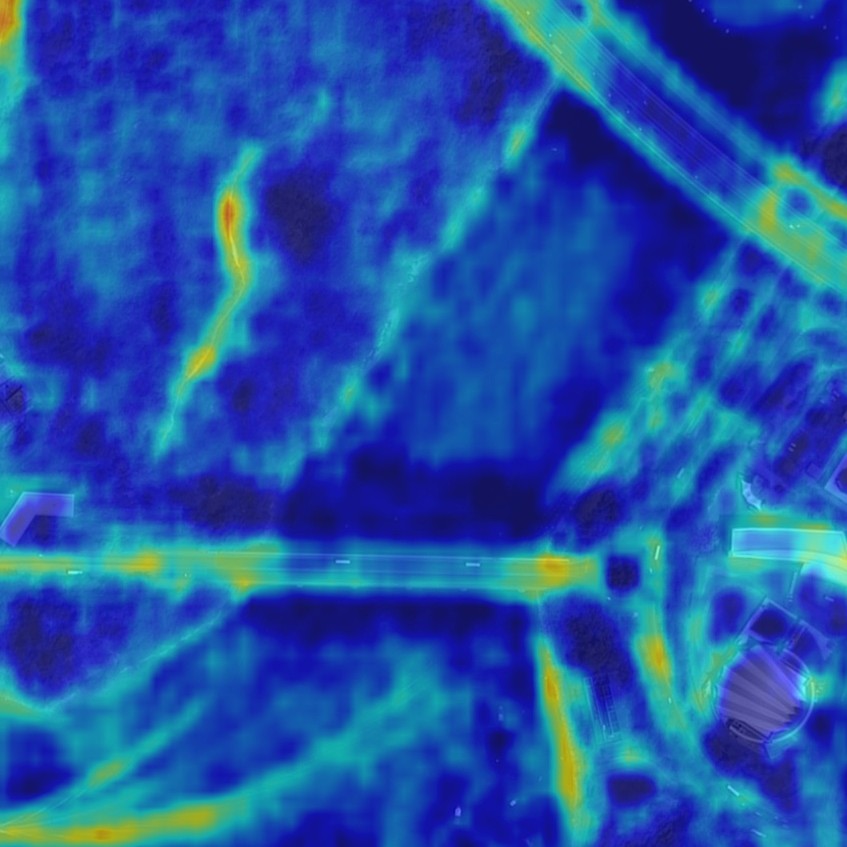}\hfill%
		\includegraphics[width=0.181\linewidth]{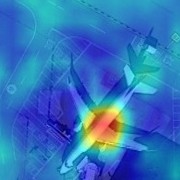}\hfill%
		\includegraphics[width=0.181\linewidth]{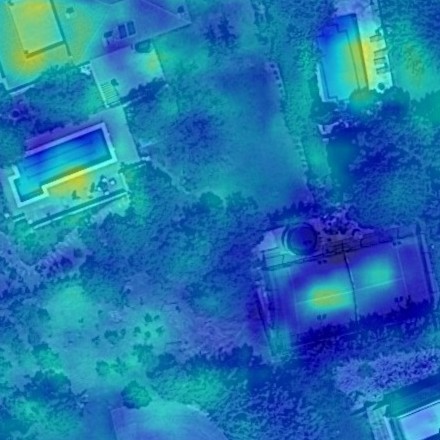}\hfill%
		\includegraphics[width=0.181\linewidth]{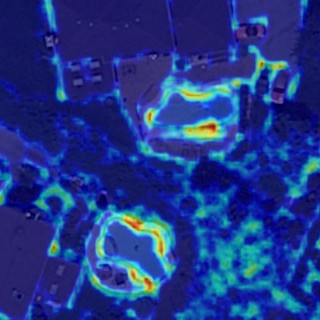}\hfill%
		\includegraphics[width=0.09\linewidth]{pic/bar80}
	\end{minipage}
	
	\begin{minipage}{0.04\linewidth}
		\centering
		\rotatebox{90}{\scriptsize w/ Gate}
	\end{minipage}\hfill%
	\begin{minipage}{0.96\linewidth}
		\includegraphics[width=0.181\linewidth]{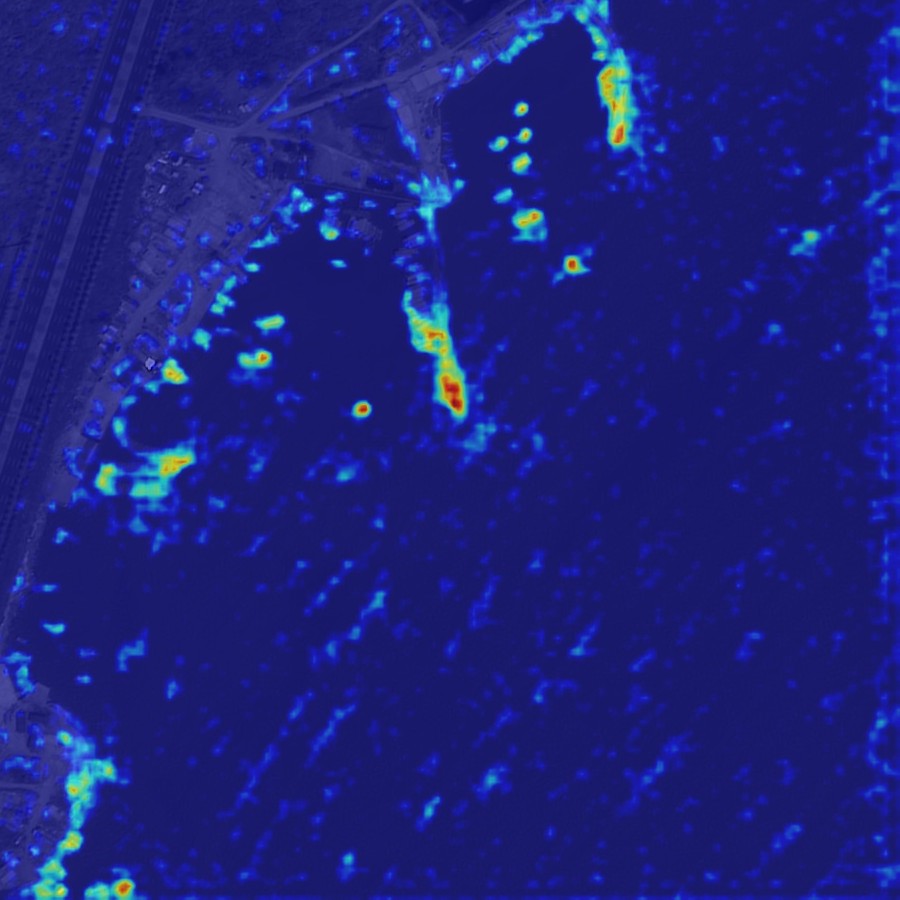}\hfill%
		\includegraphics[width=0.181\linewidth]{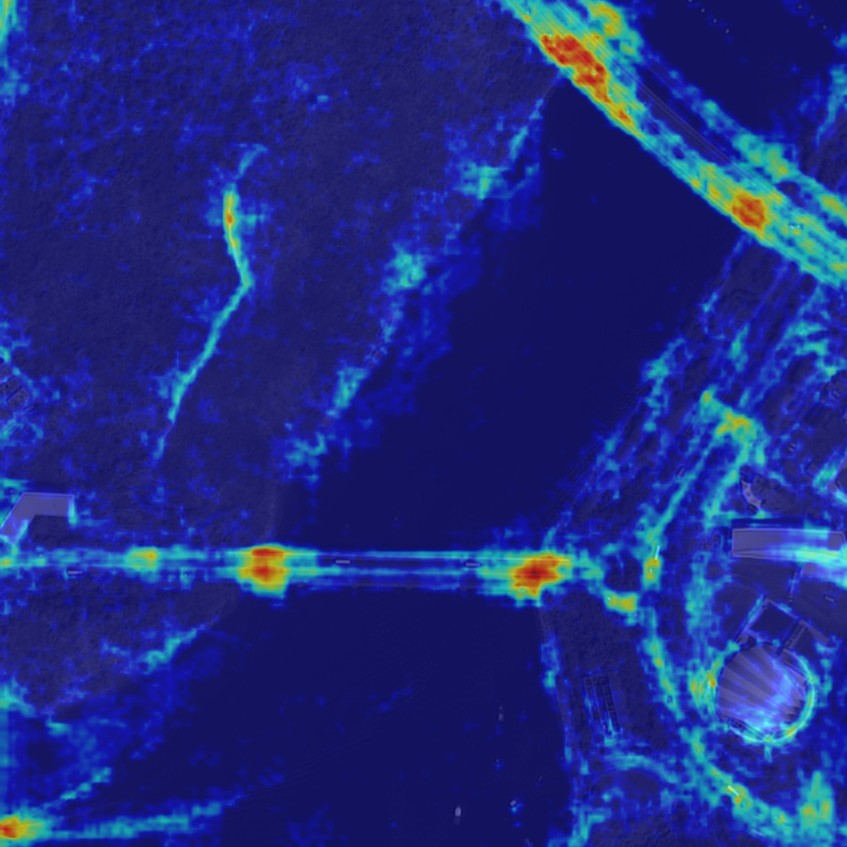}\hfill%
		\includegraphics[width=0.181\linewidth]{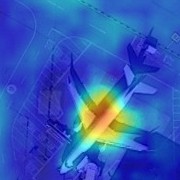}\hfill%
		\includegraphics[width=0.181\linewidth]{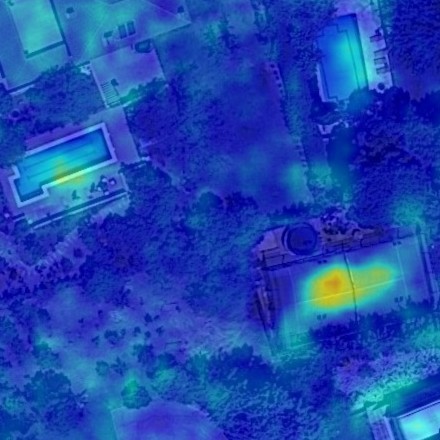}\hfill%
		\includegraphics[width=0.181\linewidth]{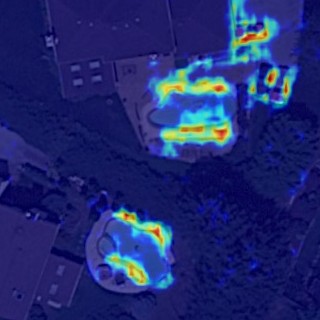}\hfill%
		\includegraphics[width=0.09\linewidth]{pic/bar80}
	\end{minipage}
	\caption{\textbf{Visualization of Semantic Gating.} Semantic Gating suppresses background high-frequency responses while maintaining object-related boundary cues.}
	\label{fig:gate_vis}
\end{figure}

Semantic Gating is designed to reduce background high-frequency responses before frequency reconstruction. Instead of treating all high-frequency signals as useful boundary cues, it uses semantic information from the deep branch to modulate the aligned detail features. As visualized in \cref{fig:gate_vis}, the features without Semantic Gating still contain scattered responses in cluttered backgrounds, whereas the gated features suppress these responses and preserve stronger activations around object regions. This supports the role of Semantic Gating as a background filter for shallow high-frequency details.

\subsection{Frequency Branch Analysis}

The frequency branch contains two key design choices: how to reconstruct the pyramid feature after frequency fusion, and which high-frequency subbands should be injected. We analyze them separately below.

\subsubsection{Wavelet-Guided Feature Reconstruction}

To investigate the effectiveness of the frequency reconstruction strategy, we compare WGFR against two Haar-based alternatives while keeping DWA and Semantic Gating unchanged. The first alternative is a standard Haar IDWT with fixed basis functions. The second is a dynamic Haar variant that predicts scalar coefficients for the basis. As shown in \cref{tab:idwt}, the standard Haar IDWT achieves 64.53\% mAP, and the dynamic Haar variant improves it to 64.84\%. WGFR further improves the result to 65.25\%, suggesting that adaptive reconstruction is more suitable for synthesizing abstract pyramid features in this detection setting.

\begin{table}[t]
	\centering
	\caption{Ablation on feature reconstruction strategies with Oriented R-CNN~\cite{orcnn} and ResNet50~\cite{resnet} on DIOR-R~\cite{dior}.}
	\label{tab:idwt}
	\setlength{\tabcolsep}{10mm}
	\resizebox{0.9\linewidth}{!}{
		\begin{tabular}{l c}
			\toprule
			Reconstruction Strategy & mAP$\uparrow$ \\
			\midrule
			Standard Haar IDWT & 64.53 \\
			Dynamic Haar IDWT & 64.84 \\
			\rowcolor{gray!20}
			\textbf{WGFR (Ours)} & \textbf{65.25} \\
			\bottomrule
	\end{tabular}}
\end{table}

\subsubsection{High-frequency subband usage}

A standard 2D-DWT decomposes features into horizontal, vertical, and diagonal high-frequency subbands, denoted as LH, HL, and HH. Since diagonal high-frequency responses can also contain background interference, we evaluate whether the HH subband is beneficial under the proposed alignment and gating design. We employ a zero-masking strategy to remove specific subbands before DWA. As shown in \cref{tab:subband}, using LH and HL already brings a clear improvement over the baseline, and further incorporating HH increases the mAP from 64.92\% to 65.25\%. This suggests that diagonal high-frequency cues are still useful for arbitrarily oriented objects when background responses are filtered by Semantic Gating.

\begin{table}[t]
	\centering
	\caption{Ablation on high-frequency subband usage. \ding{52} means that the corresponding subband is injected into the frequency branch before the DWA.}
	\label{tab:subband}
	\setlength{\tabcolsep}{5mm}
	\resizebox{0.9\linewidth}{!}{
		\begin{tabular}{ c c c c c}
			\toprule
			LH & HL & HH & mAP$\uparrow$ & $\Delta$ \\
			\midrule
			 &  &  & 63.34 & -- \\
			\ding{52} & \ding{52} &  & 64.92 & +1.58 \\
			\rowcolor{gray!20}
			\ding{52} & \ding{52} & \ding{52} & \textbf{65.25} & \textbf{+1.91} \\
			\bottomrule
	\end{tabular}}
\end{table}

\begin{figure*}[ht]
	\centering
	\begin{minipage}{0.02\linewidth}
		\centering
		\rotatebox{90}{\small Objects}
	\end{minipage}\hfill%
	\begin{minipage}{0.98\linewidth}
		\includegraphics[width=0.112\linewidth]{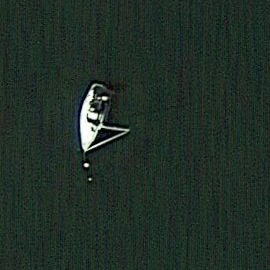}\hfill%
		\includegraphics[width=0.112\linewidth]{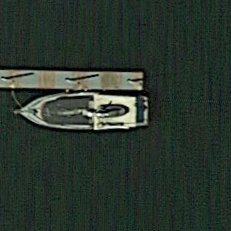}\hfill%
		\includegraphics[width=0.112\linewidth]{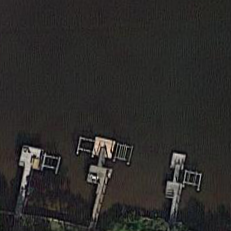}\hfill%
		\includegraphics[width=0.112\linewidth]{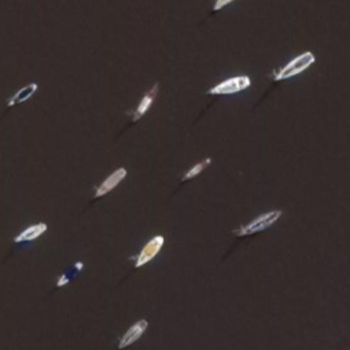}\hfill%
		\includegraphics[width=0.112\linewidth]{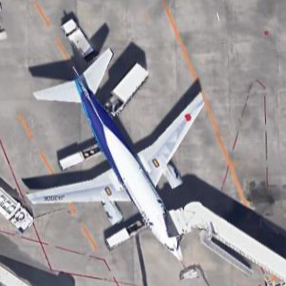}\hfill%
		\includegraphics[width=0.112\linewidth]{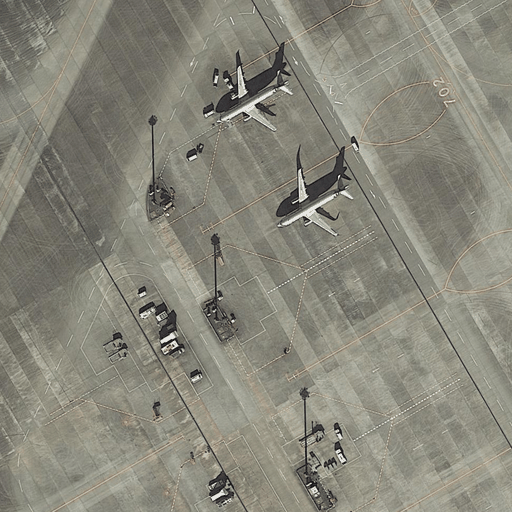}\hfill%
		\includegraphics[width=0.112\linewidth]{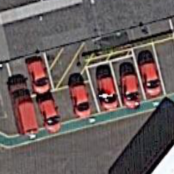}\hfill%
		\includegraphics[width=0.112\linewidth]{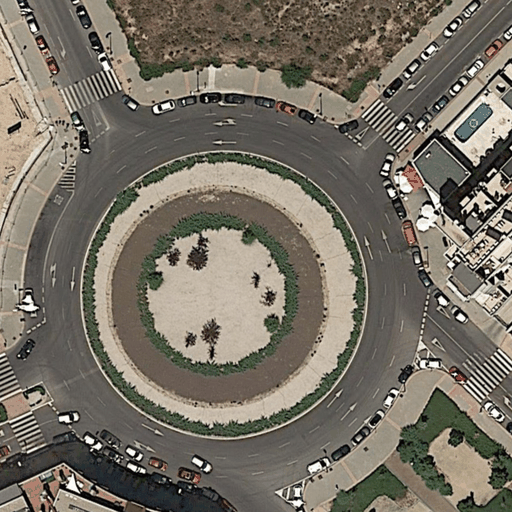}\hfill%
		\includegraphics[width=0.056\linewidth]{pic/space}
	\end{minipage}
	
	\begin{minipage}{0.02\linewidth}
		\centering
		\rotatebox{90}{\small Standard FPN}
	\end{minipage}\hfill%
	\begin{minipage}{0.98\linewidth}
		\includegraphics[width=0.112\linewidth]{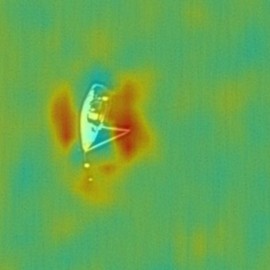}\hfill%
		\includegraphics[width=0.112\linewidth]{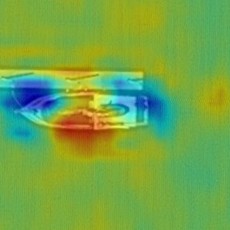}\hfill%
		\includegraphics[width=0.112\linewidth]{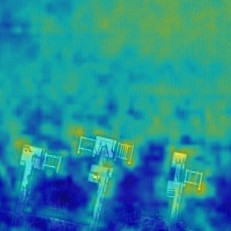}\hfill%
		\includegraphics[width=0.112\linewidth]{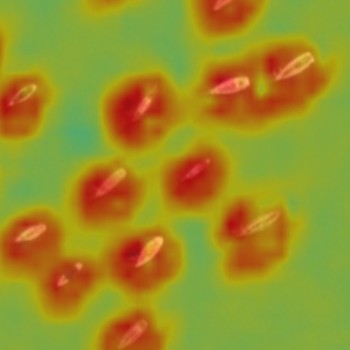}\hfill%
		\includegraphics[width=0.112\linewidth]{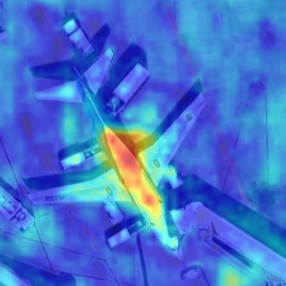}\hfill%
		\includegraphics[width=0.112\linewidth]{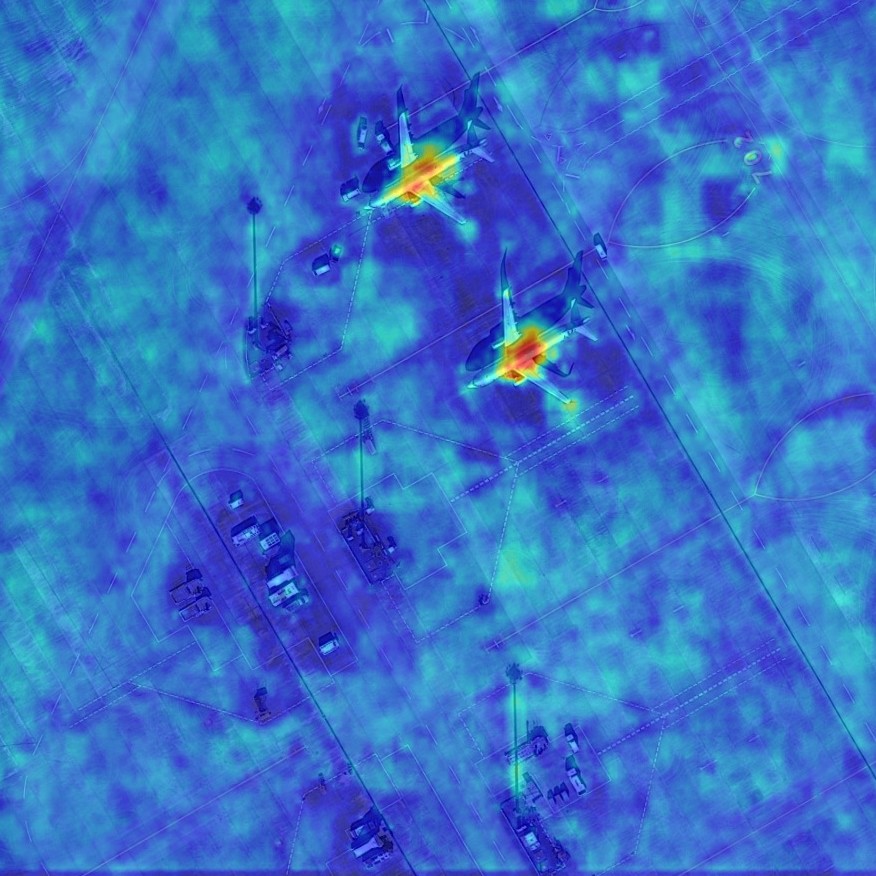}\hfill%
		\includegraphics[width=0.112\linewidth]{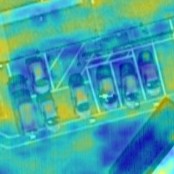}\hfill%
		\includegraphics[width=0.112\linewidth]{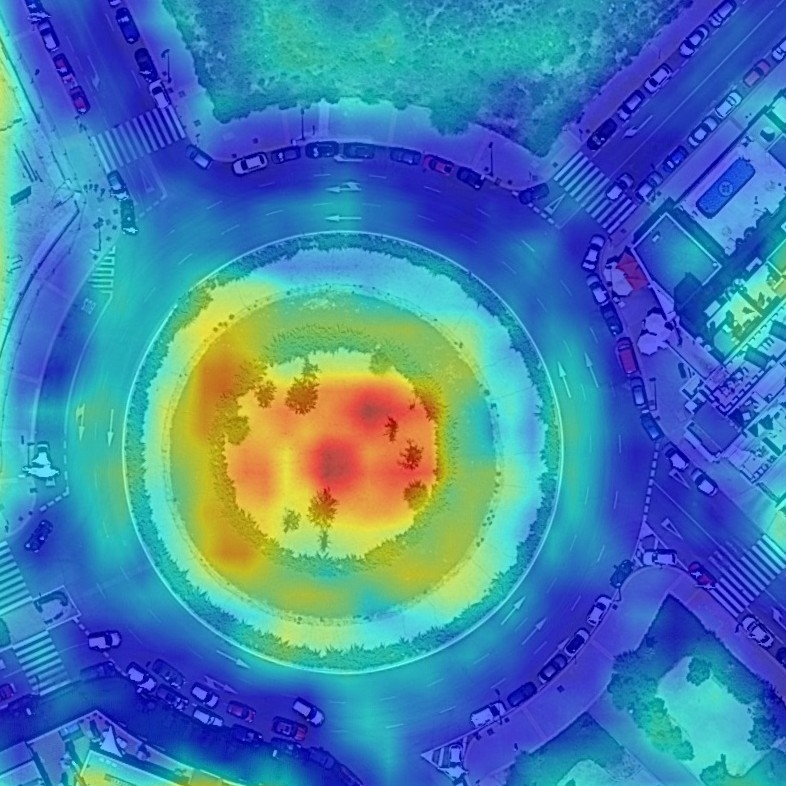}\hfill%
		\includegraphics[width=0.056\linewidth]{pic/bar80}
	\end{minipage}
	
	\begin{minipage}{0.02\linewidth}
		\centering
		\rotatebox{90}{\small Our FASA}
	\end{minipage}\hfill%
	\begin{minipage}{0.98\linewidth}
		\includegraphics[width=0.112\linewidth]{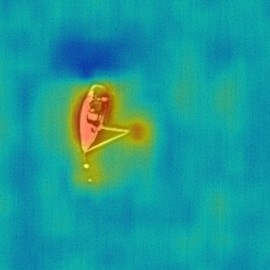}\hfill%
		\includegraphics[width=0.112\linewidth]{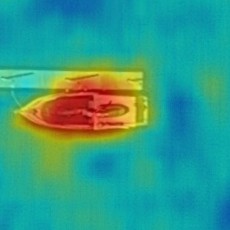}\hfill%
		\includegraphics[width=0.112\linewidth]{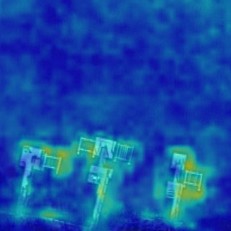}\hfill%
		\includegraphics[width=0.112\linewidth]{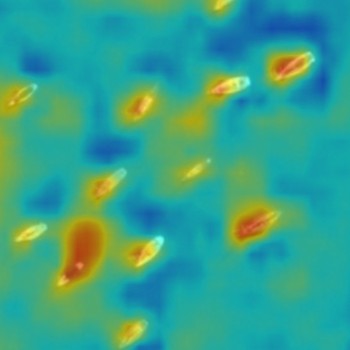}\hfill%
		\includegraphics[width=0.112\linewidth]{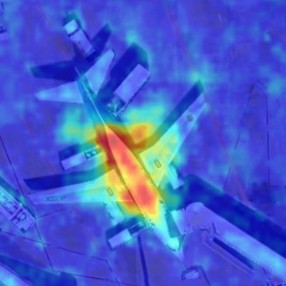}\hfill%
		\includegraphics[width=0.112\linewidth]{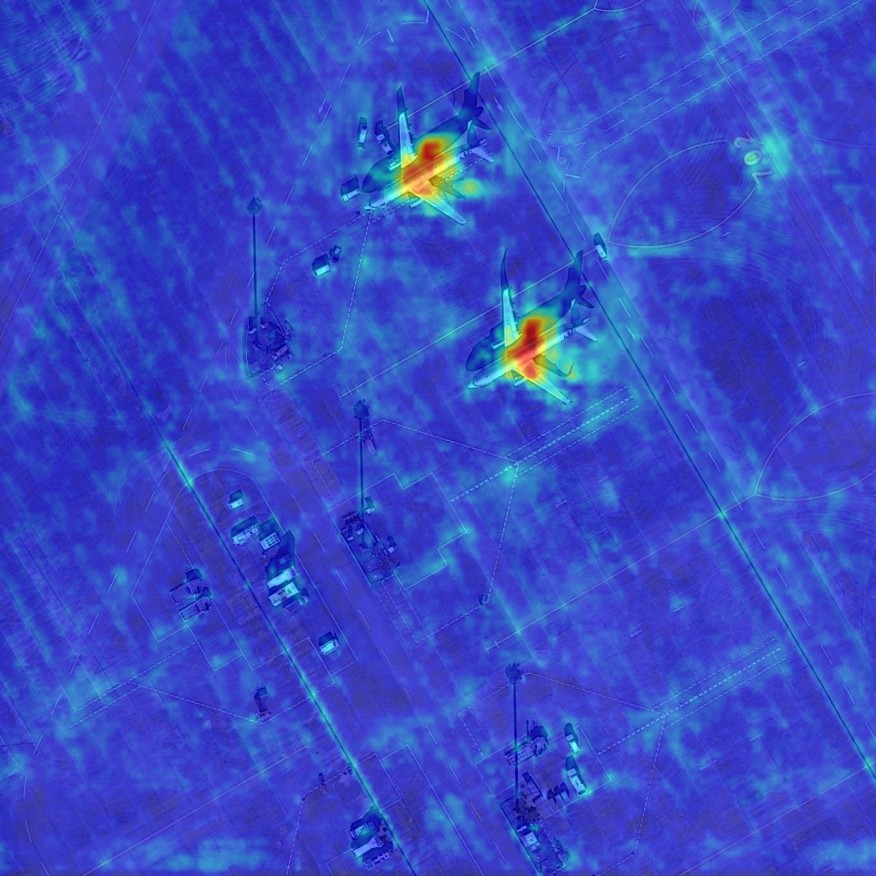}\hfill%
		\includegraphics[width=0.112\linewidth]{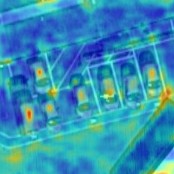}\hfill%
		\includegraphics[width=0.112\linewidth]{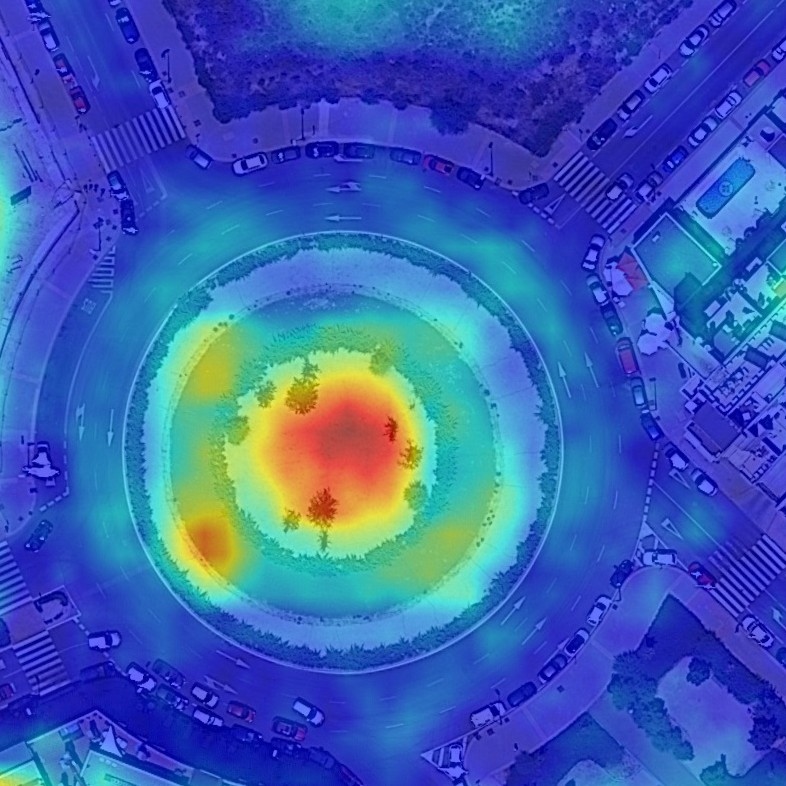}\hfill%
		\includegraphics[width=0.056\linewidth]{pic/bar80}
	\end{minipage}
	
	\caption{\textbf{Feature heatmap comparison between standard FPN and FASA.} Warmer colors indicate higher feature activation, and cooler colors indicate lower activation. Compared with the standard FPN, FASA produces more localized responses around object regions and weaker activations in cluttered backgrounds.}
	\label{fig:vis_heat}
\end{figure*}

\subsection{Parameter Analysis}

We analyze two implementation choices in FASA: the DCN kernel size and the wavelet basis. The DCN kernel size controls the search range for aligning shallow high-frequency details. As shown in \cref{tab:dcn_kernel}, a $7\times7$ kernel gives the highest mAP but substantially increases parameters and FLOPs. Therefore, we use the $3\times3$ kernel by default for a better accuracy-efficiency trade-off. We also compare Haar with more complex wavelet bases in \cref{tab:wavelet_basis}. Although smoother wavelets can be useful in signal-processing tasks, their larger spatial support can weaken local boundary coordinates under stride-2 decomposition. Haar achieves the best result due to its compact $2\times2$ support.

\begin{table}[t]
	\centering
	\caption{Ablation on DCN kernel size with Oriented R-CNN~\cite{orcnn} and ResNet50~\cite{resnet} on DIOR-R~\cite{dior}.}
	\label{tab:dcn_kernel}
	\setlength{\tabcolsep}{5mm}
	\resizebox{\linewidth}{!}{
		\begin{tabular}{c c c c}
			\toprule
			Kernel Size & \#Params$\downarrow$ & \#FLOPs$\downarrow$ & mAP$\uparrow$ \\
			\midrule
			\rowcolor{gray!20}$3 \times 3$ & 46.57M & 159.68G & 65.25 \\
			$5 \times 5$ & 47.82M & 165.17G & 64.96 \\
			$7 \times 7$ & 51.92M & 183.07G & 65.29 \\
			\bottomrule
	\end{tabular}}
\end{table}

\begin{table}[t]
	\centering
	\caption{Ablation on wavelet basis functions with Oriented R-CNN~\cite{orcnn} and ResNet50~\cite{resnet} on DIOR-R~\cite{dior}.}
	\label{tab:wavelet_basis}
	\resizebox{\linewidth}{!}{
		\begin{tabular}{c c c c c}
			\toprule
			Wavelet Basis & Symlets & Biorthogonal & Daubechies2 & Haar \\
			\midrule
			mAP & 63.98 & 63.62 & 63.94 & \textbf{65.25} \\
			\bottomrule
	\end{tabular}}
\end{table}

\subsection{Efficiency Analysis}

As shown in \cref{tab:efficiency}, FASA increases parameters by 5.44M and FLOPs by 25.22G over the standard FPN baseline in Oriented R-CNN~\cite{orcnn} with ResNet50~\cite{resnet}. The inference speed decreases from 36.0 to 26.2 FPS, while the mAP improves from 63.34\% to 65.25\%. This indicates that the proposed alignment, filtering, and reconstruction design brings a clear accuracy gain with manageable overhead.

\begin{table}[t]
	\centering
	\caption{Efficiency and complexity analysis with Oriented R-CNN~\cite{orcnn} and ResNet50~\cite{resnet} on DIOR-R~\cite{dior}.}
	\label{tab:efficiency}
	\setlength{\tabcolsep}{0.8mm}
	\resizebox{\linewidth}{!}{
		\begin{tabular}{l c c c c c c}
			\toprule
			Method & \#Params$\downarrow$ & \#FLOPs$\downarrow$ & Train Time$\downarrow$ & Memory$\downarrow$ & FPS$\uparrow$ & mAP$\uparrow$ \\
			\midrule
			Standard FPN & 41.13M & 134.46G & 5h & 5083MB & 36.0 & 63.34 \\
			+ FASA & 46.57M & 159.68G & 7h & 6363MB & 26.2 & \textbf{65.25} \\
			\bottomrule
	\end{tabular}}
\end{table}

\subsection{Feature Heatmap Visualization} 

To analyze the effect of FASA on feature representation, we compare the feature heatmaps generated by the feature-fusion module immediately before the detection head. Oriented R-CNN~\cite{orcnn} with ResNet50~\cite{resnet} is used as the baseline framework. As shown in \cref{fig:vis_heat}, the standard FPN tends to produce diffused activations in background regions. This indicates that background textures can still receive strong responses after standard top-down fusion. In contrast, FASA produces more localized activations around object regions and weaker responses in cluttered backgrounds. This observation is consistent with the design goal of FASA: aligning object-related high-frequency details and suppressing background high-frequency interference without object-level support.

\section{Conclusion}
\label{sec:conclusion}

In this work, we propose Frequency-Aware Spatial Alignment (FASA), a plug-in enhancement for FPN-based remote sensing oriented object detection. We focus on two coupled challenges in direct shallow-detail fusion: cross-level spatial misalignment of object-boundary details and background high-frequency interference. To address these challenges, FASA follows an align-filter-reconstruct design. Deformable Wavelet Alignment aligns shallow high-frequency details with deep semantic features, Semantic Gating suppresses background high-frequency responses without object-level support, and WGFR combines the processed details with the top-down semantic feature to form a residual contribution for pyramid fusion. Experiments on multiple remote sensing benchmarks show that FASA improves different backbones, detector architectures, and supervision settings. Same-setting comparisons with feature-fusion alternatives, ablation studies, and visualizations further support the effectiveness of the proposed design. In future work, it is worth exploring lighter frequency-aware alignment designs and extending this idea beyond remote sensing to broader detection scenarios.

\bibliographystyle{IEEEtran}
\bibliography{eccv2tgrs}

\begin{IEEEbiography}[{\includegraphics[width=1in,height=1.25in,clip,keepaspectratio]{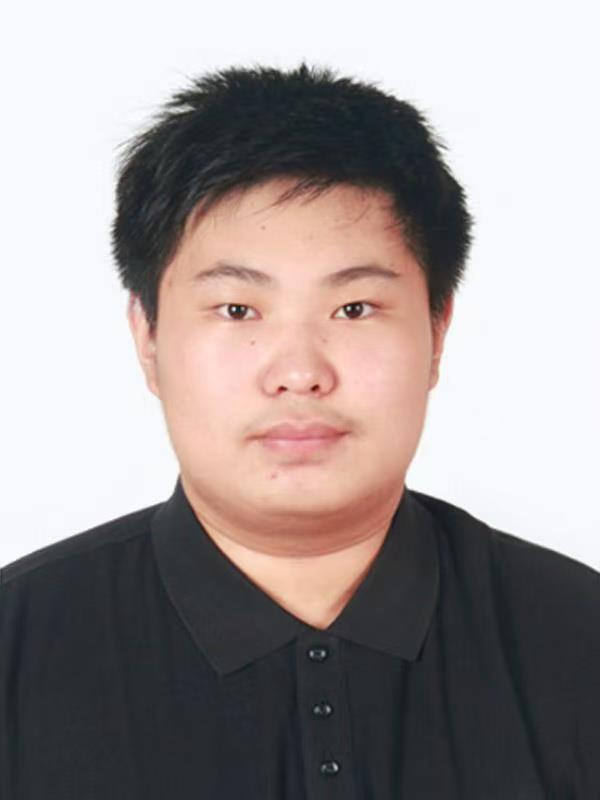}}]{Changyu Gu}
	received the B.S. degree in Artificial Intelligence from the Beijing Institute of Technology, Beijing, China, in 2025. 
	He is currently pursuing the Ph.D. degree in Computer Science and Technology with the School of Computer Science and Technology, Beijing Institute of Technology.
	His research interests include object detection, signal processing, and remote sensing.
\end{IEEEbiography}
\vspace{-3.98mm}
\begin{IEEEbiography}[{\includegraphics[width=1in,height=1.25in,clip,keepaspectratio]{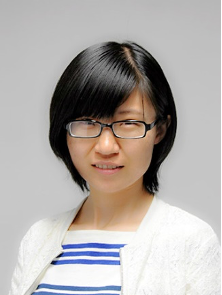}}]{Ying Fu}
	received the B.S. degree in Electronic Engineering from Xidian University in 2009, the M.S. degree in Automation from Tsinghua University in 2012, and the Ph.D. degree in Information Science and Technology from the University of Tokyo in 2015. 
	She is currently a professor at the School of Computer Science and Technology, Beijing Institute of Technology. Her research interests include physics-based vision, image and video processing, and computational photography. 
\end{IEEEbiography}
\vspace{-3.98mm}
\begin{IEEEbiography}[{\includegraphics[width=1in,height=1.25in,clip,keepaspectratio]{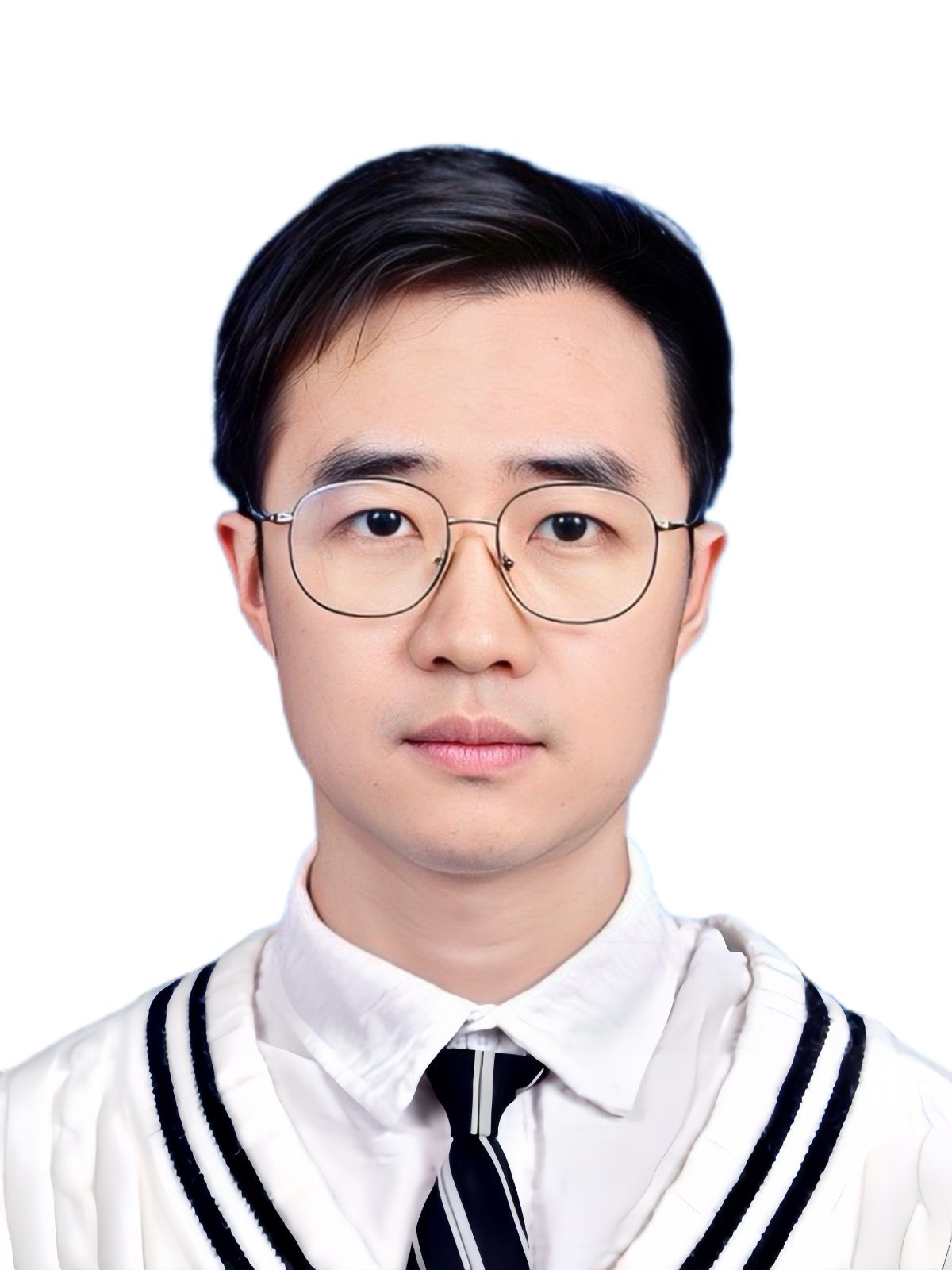}}]{Linwei Chen}
	received the B.S. degree in mechanical engineering and automation from the China University of Geosciences, Beijing, China, in 2019, the M.S. degree in software engineering from the Beijing Institute of Technology, Beijing, China, in 2021, and the Ph.D. degree from the School of Computer Science and Technology, Beijing Institute of Technology, in 2025. He is currently a Postdoctoral Fellow at The University of Hong Kong. His research interests include frequency learning, image segmentation, object detection, representation learning, and medical large language models.
\end{IEEEbiography}
\vspace{-3.98mm}
\begin{IEEEbiography}[{\includegraphics[width=1in,height=1.25in,clip,keepaspectratio]{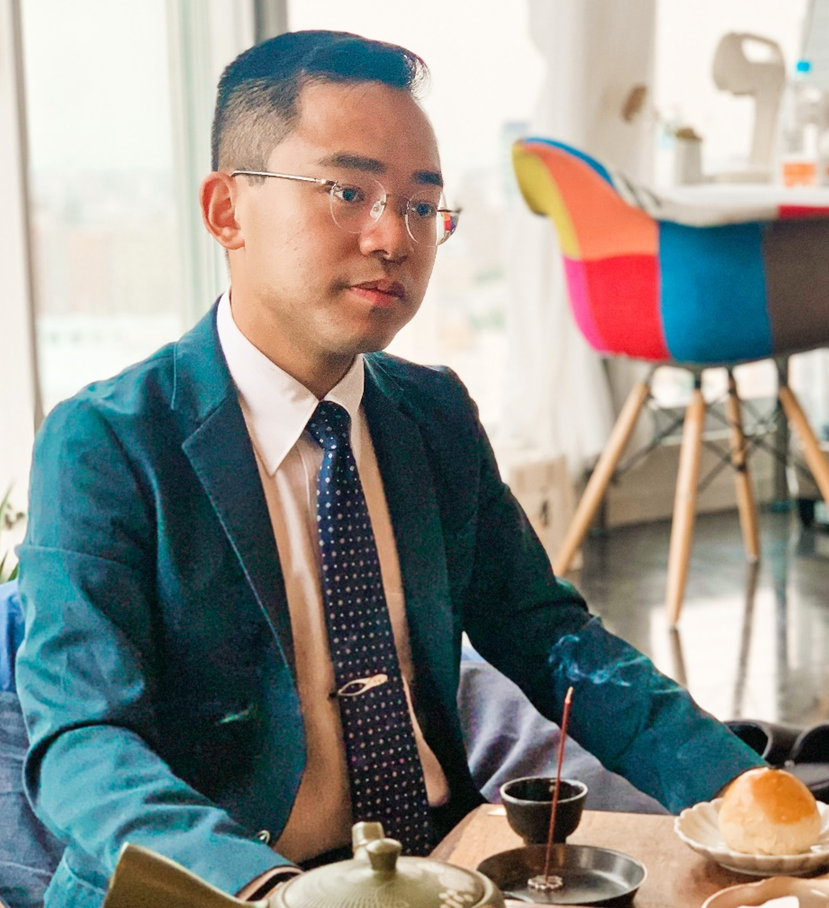}}]{Lin Gu}
	completed his Ph.D. studies at the Australian National University and NICTA (Now Data61) in 2014. After that, he was associated with the National Institute of Informatics in Tokyo and the Bioinformatics Institute, A*STAR, Singapore. He is currently an Assistant Professor at the Research Institute of Electrical Communication, Tohoku University, Sendai, Japan. His research covers a wide range of topics, encompassing computer vision, medical imaging, and AI for science.

\end{IEEEbiography}

\end{document}